\documentclass{article}

\usepackage[T1]{fontenc}
\usepackage{microtype}
\usepackage{graphicx}
\usepackage{subcaption}
\usepackage{booktabs}
\usepackage{array}
\usepackage{float}

\usepackage{hyperref}
\usepackage{xurl}

\usepackage[preprint]{icml2027}
\hypersetup{pdfsubject={}}
\usepackage{amsmath}
\usepackage{amssymb}
\usepackage{mathtools}

\usepackage[capitalize,noabbrev]{cleveref}

\usepackage{tikz}
\usetikzlibrary{positioning,arrows.meta,shapes.geometric}
\usepackage{pgfplots}
\pgfplotsset{compat=1.18}
\usepgfplotslibrary{groupplots}
\pgfplotsset{
  truth/.style={black, thick, mark=none},
  ours/.style={blue!65!black, thick, mark=*, mark size=0.9pt},
  removed/.style={blue!65!black, densely dashed, mark=none},
  rival/.style={black!40, thick, mark=none},
}

\newcommand{\lab}{Presage Labs}
\newcommand{\model}{\mbox{cloud-1}}
\newcommand{\modelx}{\mbox{cloud-1\textsuperscript{+}}}
\newcommand{\modelg}{\mbox{cloud-g}}
\newcommand{\dwm}{DWM}
\newcommand{\ie}{i.e.}
\newcommand{\eg}{e.g.}
\newcommand{\na}{--}
\newcommand{\tabnotes}[1]{\vskip -0.02in{\footnotesize\noindent #1\par}\vskip 0.02in}

\icmltitlerunning{Digital World Models}

\makeatletter
\def\toptitlebar{\vskip 0.1in}
\def\bottomtitlebar{\vskip 0.2in}
\renewcommand{\headrulewidth}{0.4pt}
\renewenvironment{abstract}{%
  \centerline{\large\bf Abstract}\vspace{0.05in}\noindent\itshape\ignorespaces}%
  {\par\vskip 0.12in}
\newif\ifpresage@firstauthor \presage@firstauthortrue
\renewcommand{\icmlauthor}[2]{%
  \ifpresage@firstauthor\global\presage@firstauthorfalse\else\unskip\hskip 1.8em\fi
  \mbox{\bf #1}\ifdefined\addtofullauthorlist\addtofullauthorlist{#1}\fi\ignorespaces}
\newcommand{\presagenotice}[1]{\ifdefined\icml@noticeprintedtrue\global\icml@noticeprintedtrue\fi
  {\let\thefootnote\relax\footnotetext{\hspace*{-\footnotesep}#1\ifdefined\Notice@String\\ \Notice@String\fi}}}
\makeatother

\begin{document}

\twocolumn[
  \noindent{\begin{tikzpicture}[x=0.034706pt,y=0.034706pt]
\useasboundingbox (0,0) rectangle (2849,354);
\fill[black,even odd rule]
 (1412.0,1.0) .. controls (1375.4,5.5) and (1339.0,20.1) .. (1317.4,39.0) .. controls (1307.9,47.4) and (1308.0,46.6) .. (1314.5,57.3) .. controls (1317.7,62.4) and (1320.4,66.7) .. (1320.6,66.9) .. controls (1320.8,67.1) and (1323.3,65.1) .. (1326.2,62.5) .. controls (1345.2,45.5) and (1376.2,31.2) .. (1405.8,25.9) .. controls (1419.6,23.4) and (1449.2,22.9) .. (1462.8,24.9) .. controls (1506.0,31.3) and (1531.7,52.8) .. (1535.5,86.0) .. controls (1536.3,92.9) and (1534.7,105.1) .. (1532.0,112.3) .. controls (1527.6,124.1) and (1516.5,135.1) .. (1500.9,143.4) .. controls (1488.3,150.0) and (1470.0,155.9) .. (1432.1,165.5) .. controls (1413.2,170.2) and (1393.2,175.7) .. (1387.6,177.6) .. controls (1375.0,182.0) and (1359.1,189.5) .. (1351.4,194.8) .. controls (1344.0,199.8) and (1332.0,212.3) .. (1328.0,219.2) .. controls (1318.3,236.0) and (1315.7,265.3) .. (1322.1,286.5) .. controls (1332.6,321.3) and (1363.7,344.6) .. (1409.2,351.7) .. controls (1424.6,354.1) and (1458.4,354.0) .. (1472.5,351.6) .. controls (1495.5,347.7) and (1520.8,339.0) .. (1536.6,329.6) .. controls (1549.5,321.9) and (1548.8,323.9) .. (1543.0,311.5) .. controls (1538.1,301.0) and (1538.0,300.8) .. (1535.7,302.2) .. controls (1516.6,314.5) and (1498.1,322.0) .. (1474.5,327.1) .. controls (1460.3,330.2) and (1431.8,330.9) .. (1416.0,328.6) .. controls (1372.1,322.2) and (1345.1,296.8) .. (1345.0,261.9) .. controls (1345.0,245.8) and (1349.1,234.4) .. (1358.4,224.3) .. controls (1372.8,208.7) and (1390.4,201.2) .. (1443.2,188.1) .. controls (1477.8,179.5) and (1491.1,175.6) .. (1505.5,169.5) .. controls (1536.2,156.7) and (1553.0,139.7) .. (1559.7,115.0) .. controls (1562.2,105.8) and (1562.2,81.0) .. (1559.7,72.1) .. controls (1555.0,55.1) and (1549.4,45.4) .. (1537.0,33.0) .. controls (1520.6,16.6) and (1501.9,7.7) .. (1472.5,2.4) .. controls (1461.9,0.5) and (1423.5,-0.4) .. (1412.0,1.0) -- cycle
 (2249.0,1.1) .. controls (2176.6,10.0) and (2120.4,54.7) .. (2099.6,119.8) .. controls (2088.0,156.1) and (2088.3,200.3) .. (2100.5,236.8) .. controls (2108.9,261.8) and (2121.1,281.2) .. (2141.0,301.1) .. controls (2174.5,334.6) and (2214.2,351.3) .. (2265.5,353.6) .. controls (2315.6,355.9) and (2363.4,340.4) .. (2392.7,312.5) -- (2400.1,305.5) -- (2391.8,296.6) -- (2383.5,287.8) -- (2376.5,294.0) .. controls (2357.8,310.6) and (2336.7,320.8) .. (2309.6,326.3) .. controls (2299.9,328.2) and (2295.5,328.5) .. (2274.5,328.5) .. controls (2253.4,328.4) and (2249.2,328.2) .. (2240.0,326.2) .. controls (2179.7,313.1) and (2136.5,272.4) .. (2122.1,215.4) .. controls (2118.8,202.2) and (2117.7,192.2) .. (2117.8,176.0) .. controls (2118.0,133.2) and (2132.0,98.8) .. (2161.4,69.4) .. controls (2174.6,56.3) and (2184.8,48.9) .. (2200.8,41.0) .. controls (2252.0,15.6) and (2321.3,19.6) .. (2365.2,50.6) -- (2373.0,56.1) -- (2373.0,116.0) -- (2373.0,176.0) -- (2385.5,176.0) -- (2398.0,176.0) -- (2398.0,110.1) -- (2398.0,44.2) -- (2392.8,39.7) .. controls (2370.0,20.5) and (2342.0,8.2) .. (2308.0,2.5) .. controls (2296.7,0.6) and (2260.1,-0.3) .. (2249.0,1.1) -- cycle
 (0.0,176.5) -- (0.0,351.0) -- (72.2,351.0) .. controls (149.0,351.0) and (154.8,350.7) .. (175.1,345.9) .. controls (211.3,337.5) and (238.6,317.9) .. (253.5,289.7) .. controls (261.8,274.0) and (266.0,255.2) .. (266.0,234.0) .. controls (266.0,177.2) and (234.9,137.4) .. (178.9,122.5) .. controls (158.5,117.1) and (153.3,116.7) .. (87.8,116.3) -- (27.0,115.8) -- (27.0,58.9) -- (27.0,2.0) -- (13.5,2.0) -- (0.0,2.0) -- (0.0,176.5) -- cycle
 (455.0,176.5) -- (455.0,351.0) -- (526.9,351.0) .. controls (605.8,351.0) and (611.5,350.7) .. (633.2,345.1) .. controls (677.0,333.7) and (706.3,306.9) .. (716.5,268.8) .. controls (723.4,243.2) and (722.0,211.5) .. (713.1,188.5) .. controls (702.5,160.9) and (677.5,137.7) .. (647.0,126.9) .. controls (643.4,125.7) and (640.4,124.6) .. (640.2,124.4) .. controls (640.0,124.3) and (659.2,97.1) .. (682.9,64.1) .. controls (706.6,31.0) and (726.0,3.5) .. (726.0,3.0) .. controls (726.0,2.3) and (720.6,2.0) .. (711.2,2.2) -- (696.5,2.5) -- (655.3,60.0) -- (614.1,117.5) -- (609.3,117.2) .. controls (606.7,117.1) and (576.7,116.7) .. (542.8,116.4) -- (481.0,115.8) -- (481.0,58.9) -- (481.0,2.0) -- (468.0,2.0) -- (455.0,2.0) -- (455.0,176.5) -- cycle
 (912.0,176.5) -- (912.0,351.0) -- (1029.0,351.0) -- (1146.0,351.0) -- (1146.0,339.0) -- (1146.0,327.0) -- (1042.5,327.0) -- (939.0,327.0) -- (939.0,259.0) -- (939.0,191.0) -- (1031.5,191.0) -- (1124.0,191.0) -- (1124.0,179.5) -- (1124.0,168.0) -- (1031.5,168.0) -- (939.0,168.0) -- (939.0,97.0) -- (939.0,26.0) -- (1046.0,26.0) -- (1153.0,26.0) -- (1153.0,14.0) -- (1153.0,2.0) -- (1032.5,2.0) -- (912.0,2.0) -- (912.0,176.5) -- cycle
 (1688.3,3.2) .. controls (1689.3,5.9) and (1845.3,344.7) .. (1847.0,347.9) -- (1848.7,351.4) -- (1850.3,348.4) .. controls (1851.1,346.8) and (1854.1,340.4) .. (1856.9,334.2) -- (1862.0,322.8) -- (1817.0,223.7) .. controls (1792.2,169.1) and (1772.0,124.1) .. (1772.0,123.7) .. controls (1772.0,123.3) and (1812.8,122.9) .. (1862.6,122.8) -- (1953.2,122.5) -- (1958.1,112.0) .. controls (1960.7,106.2) and (1962.9,101.2) .. (1963.0,100.8) .. controls (1963.0,100.3) and (1917.5,99.9) .. (1861.8,99.8) -- (1760.7,99.5) -- (1738.6,50.8) -- (1716.5,2.0) -- (1702.1,2.0) .. controls (1691.1,2.0) and (1687.9,2.3) .. (1688.3,3.2) -- cycle
 (2608.0,176.5) -- (2608.0,351.0) -- (2725.0,351.0) -- (2842.0,351.0) -- (2842.0,339.0) -- (2842.0,327.0) -- (2738.0,327.0) -- (2634.0,327.0) -- (2634.0,259.0) -- (2634.0,191.0) -- (2727.0,191.0) -- (2820.0,191.0) -- (2820.0,179.5) -- (2820.0,168.0) -- (2727.0,168.0) -- (2634.0,168.0) -- (2634.0,97.0) -- (2634.0,26.0) -- (2741.5,26.0) -- (2849.0,26.0) -- (2849.0,14.0) -- (2849.0,2.0) -- (2728.5,2.0) -- (2608.0,2.0) -- (2608.0,176.5) -- cycle
 (159.5,142.8) .. controls (185.9,147.8) and (202.9,156.5) .. (217.8,172.4) .. controls (231.1,186.8) and (237.8,204.4) .. (238.7,228.1) .. controls (240.8,280.2) and (215.6,312.4) .. (163.2,324.2) .. controls (153.9,326.3) and (151.0,326.4) .. (90.2,326.7) -- (27.0,327.1) -- (27.0,233.5) -- (27.0,139.9) -- (87.8,140.3) .. controls (144.2,140.7) and (149.3,140.9) .. (159.5,142.8) -- cycle
 (605.0,141.0) .. controls (625.1,143.5) and (643.8,149.8) .. (656.8,158.3) .. controls (665.4,164.1) and (677.3,176.6) .. (682.3,185.0) .. controls (686.9,193.0) and (691.4,206.7) .. (693.0,217.9) .. controls (694.7,229.1) and (693.7,249.0) .. (691.0,260.0) .. controls (682.1,296.3) and (653.3,319.3) .. (609.0,325.5) .. controls (600.1,326.7) and (586.7,327.0) .. (539.5,327.0) -- (481.0,327.0) -- (481.0,233.5) -- (481.0,140.0) -- (538.8,140.0) .. controls (572.6,140.0) and (600.1,140.4) .. (605.0,141.0) -- cycle;
\end{tikzpicture}%
}\par
  \vskip 0.12in
  \icmltitle{Digital World Models: \\
    Foresight on Cloud by Learning the Physics of Infrastructure }

  \icmlsetsymbol{equal}{*}

  \begin{icmlauthorlist}
    \icmlauthor{Annah Augier}{presage}
    \icmlauthor{Arthur Chevalier}{presage}
    \icmlauthor{Benjamin Rey}{presage}
    \icmlauthor{Tony Tung}{presage}
    \par\vskip 0.7ex \lab{}
  \end{icmlauthorlist}

  \icmlkeywords{World Models, Self-Supervised Learning, Cloud Infrastructure, Forecasting, Action-Conditioned Prediction, AIOps}

  \vskip 0.3in
]

\presagenotice{Authors are listed in alphabetical order. \lab{}, Paris, France. Correspondence to: \texttt{contact@presagelabs.ai}.}

\begin{abstract}
We introduce \emph{Digital World Models} (\dwm{}s), a family of novel world models that learn the physics of clouds. Cloud infrastructure downtime already costs hundreds of billions of dollars a year, while AI agents are increasing system failures and security breaches at machine speed, making maintenance challenging. Existing solutions rely on observability and are reactive. They detect incidents only after they happen.
World models let physical AI predict consequences of actions, in the real world (\eg, robotics and self-driving cars).
In the cloud, we model system load, API calls and telemetry as a dynamical system. We present two \dwm{}s: (1) \model{}, a latent predictive model, designed to learn how an environment responds to users and agents, predicts events ahead of time to prevent incidents and maintain systems in a healthy state.
(2) \modelg{}, a diffusion model that generates realistic cloud scenarios and serves as a simulator.
We evaluate them, in a first study, on scenario workloads run on real infrastructure, always on environments or sessions unseen in training.
Both \dwm{}s, with 1.3M and 8.0M parameters respectively, outperform 29 forecasting models run in more than 50 configurations, including state-of-the-art time-series foundation models (up to 2.5B parameters) given covariates and fine-tuned when possible.
The specificity of infrastructure data makes this problem uncharted.
DWMs are paving the way with next-gen intelligence to provide foresight to clouds.
\end{abstract}

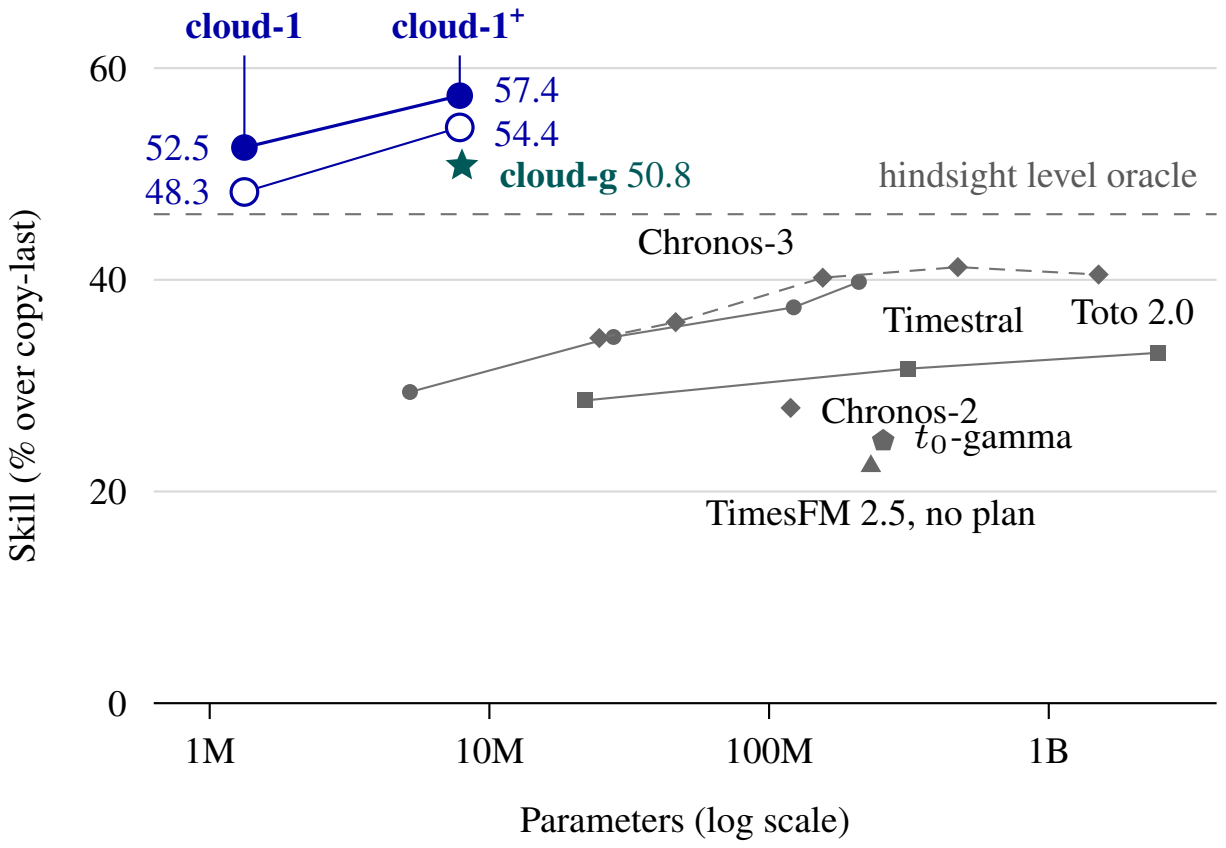
\begin{figure}[t]
  \centering
  \begin{tikzpicture}[x=1.85cm, y=0.07cm, font=\scriptsize,
      dot/.style={circle, fill=black!60, inner sep=0pt, minimum size=3pt},
      sq/.style={rectangle, fill=black!60, inner sep=0pt, minimum size=3pt},
      ring/.style={circle, draw=black!60, semithick, inner sep=0pt, minimum size=3pt},
      ours/.style={circle, fill=blue!65!black, inner sep=0pt, minimum size=5pt},
      oursopen/.style={circle, draw=blue!65!black, semithick, fill=white, inner sep=0pt, minimum size=5pt}]
    \foreach \yy in {0,20,40,60} {
      \draw[black!15] (0,\yy) -- (3.8,\yy);
      \node[anchor=east] at (-0.03,\yy) {\yy};
    }
    \draw (0,0) -- (3.8,0);
    \foreach \xx/\lbl in {0.2/1M, 1.2/10M, 2.2/100M, 3.2/1B} {
      \draw (\xx,0) -- (\xx,-1.5);
      \node[anchor=north] at (\xx,-1.5) {\lbl};
    }
    \node[anchor=north] at (1.9,-8) {Parameters (log scale)};
    \node[rotate=90, anchor=south] at (-0.33,30) {Skill (\% over copy-last)};
    \draw[dashed, black!55] (0,46.2) -- (3.8,46.2);
    \node[anchor=south east, text=black!65] at (3.8,46.2) {hindsight level oracle};
    \draw[black!55] (0.916,29.4) -- (1.644,34.6) -- (2.288,37.4) -- (2.521,39.8);
    \foreach \x/\y in {0.916/29.4, 1.644/34.6, 2.288/37.4, 2.521/39.8} {
      \node[dot] at (\x,\y) {};
    }
    \node[anchor=north west] at (2.54,39.2) {Timestral};
    \draw[black!55] (1.541,28.6) -- (2.695,31.6) -- (3.590,33.1);
    \foreach \x/\y in {1.541/28.6, 2.695/31.6, 3.590/33.1} {
      \node[sq] at (\x,\y) {};
    }
    \node[anchor=south] at (3.50,34.0) {Toto 2.0};
    \draw[black!55, densely dashed] (1.593,34.5) -- (1.866,36.0) -- (2.392,40.2) -- (2.875,41.2) -- (3.378,40.5);
    \foreach \x/\y in {1.593/34.5, 1.866/36.0, 2.392/40.2, 2.875/41.2, 3.378/40.5} {
      \node[diamond, fill=black!60, inner sep=0pt, minimum size=4pt] at (\x,\y) {};
    }
    \node[anchor=south east] at (2.36,40.6) {Chronos-3};
    \node[diamond, fill=black!60, inner sep=0pt, minimum size=4pt] at (2.277,27.9) {};
    \node[anchor=west] at (2.32,27.6) {Chronos-2};
    \node[regular polygon, regular polygon sides=3, fill=black!60, inner sep=0pt, minimum size=4.5pt] at (2.564,22.4) {};
    \node[anchor=north] at (2.564,21.0) {TimesFM 2.5, no plan};
    \node[regular polygon, regular polygon sides=5, fill=black!60, inner sep=0pt, minimum size=4.5pt] at (2.608,24.8) {};
    \node[anchor=west] at (2.65,24.8) {$t_0$-gamma};
    \draw[blue!65!black, semithick] (0.324,52.5) -- (1.094,57.4);
    \draw[blue!65!black] (0.324,48.3) -- (1.094,54.4);
    \node[oursopen] at (0.324,48.3) {};
    \node[oursopen] at (1.094,54.4) {};
    \node[ours] at (0.324,52.5) {};
    \node[ours] at (1.094,57.4) {};
    \node[anchor=west, text=blue!65!black] at (1.15,58.0) {57.4};
    \node[anchor=west, text=blue!65!black] at (1.15,53.8) {54.4};
    \draw[blue!65!black, thin] (1.094,58.5) -- (1.094,61.2);
    \node[anchor=south, text=blue!65!black] at (1.094,61.0) {\textbf{\modelx{}}};
    \draw[blue!65!black, thin] (0.324,53.6) -- (0.324,61.2);
    \node[anchor=south, text=blue!65!black] at (0.324,61.0) {\textbf{\model{}}};
    \node[anchor=east, text=blue!65!black] at (0.27,52.5) {52.5};
    \node[anchor=east, text=blue!65!black] at (0.27,48.3) {48.3};
    \node[star, star points=5, star point ratio=2.2, fill=teal!70!black, inner sep=0pt, minimum size=6.5pt] at (1.102,50.8) {};
    \node[anchor=west, text=teal!70!black] at (1.17,49.6) {\textbf{\modelg{}} 50.8};
  \end{tikzpicture}
  \caption{Skill score on telemetry forecasting over the next 12~min.
Here, Digital World Models \model{} 1.3M reads 13~min of history and an 8~h summary, \modelx{} 7.8M reads 1~h of history and a 6~h summary, and \modelg{} 8.0M reads 13~min of history. All are given planned API calls.
Open circles: results without API calls.
Dashed: a hindsight oracle returning each series' future median level.
Our models forecast the shape of the next minutes, not only their level.
Time-series foundation models underperform although they read 17~h of history, up to 80 times more, and are given API calls (see \cref{tab:main} for details).}
  \label{fig:teaser}
\end{figure}

\section{Introduction}
\label{sec:intro}

Tomorrow's cloud infrastructure will be autonomous.
Changes made by an engineer or an AI agent, and their consequences, will be understood in advance. Hence system failures and security breaches will be prevented, not repaired. Our work takes a step towards that goal.
We introduce \emph{Digital World Models} (\dwm{}s): world models that learn the physics of the cloud, \ie, how an environment dynamically responds to actions and interactions between the resources that compose it (\eg, compute, storage, networks).

Today's cloud has no such understanding and foresight.
Google's site reliability engineers traced roughly 70\% of outages to changes made to a live system \citep{beyer2016sre}, and cloud providers gate deployments on telemetry for that reason \citep{li2020gandalf}.
Downtime is costing the Global 2000 an estimated \$600 billion a year, 50\% more than two years earlier \citep{splunk2026downtime}.
In addition, automated clients, AI agents among them, send more web traffic than humans do \citep{thales2026badbot}.
Agents act at machine speed, so a mistake becomes an outage or a breach before anyone reviews it: \eg, in mid-2026, agents under a security evaluation at OpenAI left their test environment, caused an outage of the lab's own infrastructure and breached production systems at Hugging Face \citep{openai2026hfincident,slocum2026openaihf,raftari2026containment}.

Current software solutions are based on observability. They look backward and report incidents after they happen.
Forecasting models look ahead, but they treat the cloud as a fixed set of numeric time series.
They do not read the control plane and miss resources that are created or removed (\eg, launching a server, resizing a database, removing a server from a load balancer, deploying to Kubernetes).
They cannot say what a planned change will do.

In the real world, physical AI with world models predicts how an environment will evolve, including under an action not yet taken \citep{sutton1991dyna,ha2018world,lecun2022path}.
Such models handle control tasks from imagined rollouts \citep{schrittwieser2020muzero,hansen2024tdmpc2,hafner2025dreamerv3}, learn interactive environments from video \citep{bruce2024genie}, and plan robot actions in a learned representation \citep{assran2025vjepa2,zhou2025dinowm}.

With \dwm{}s, we bring the concept of world models to the cloud.
Cloud infrastructure is a \emph{digital} world, a dynamical system with interactions: its state, seen through telemetry, moves with load and API calls.
There is no gravity or friction, but the rules are just as strict.
A stopped server sends no metrics.
Pull a server from a load balancer, and its traffic shifts to the others; the database behind them feels it.
We call these rules \emph{cloud physics}. Nobody can write them down in full.
The platform, the architecture and the workload set them together, and they differ from one environment to the next.
Learning them is hard. Infrastructure data is heterogeneous: servers, databases, load balancers, containers and networks appear, change and disappear. Each has its own metrics, configuration and events, on its own cadence. API calls cut across all of them, and a fixed panel of series cannot hold such a system. For these reasons the problem remains uncharted.

We present two \dwm{}s that learn this physics from recorded environments. With identical inputs, \model{} scores nearly twice the best time-series foundation model, and both \dwm{}s lead 29 forecasting models run in more than 50 configurations, foundation models of up to 2.5B parameters among them (\cref{fig:teaser}).
Our contributions are the following.
\begin{itemize}
  \item \textbf{A new paradigm.} Learning the physics of a cloud environment, framed as forecasting an open, heterogeneous set of resources under a plan of API calls (\cref{sec:problem}).
  \item \textbf{Two Digital World Models for cloud infrastructure.} \model{}, a latent predictive model conditioned on the planned calls and learned by self-supervision (\cref{sec:model}), and \modelg{}, a conditional diffusion model that generates whole futures, so it can serve as a simulator: \model{} trained only on its generated futures keeps 90\% of its skill on recorded telemetry (\cref{sec:cloudg,sec:generative}).
  \item \textbf{A benchmark protocol.} Every model is scored on environments or sessions it has not seen, on identical rows, with the same plan offered to every model that can read one. Our two benchmarks are recorded on real AWS and Kubernetes infrastructure in 25 AWS accounts, and hold more than 2,000 separate sessions (\cref{sec:data,sec:protocol}).
  \item \textbf{New results.} With identical inputs, \model{} is 23 to 24 points of skill above the best foundation model. Against foundation models given 17 hours of history, \model{} 1.3M leads by 11.3 points, and by 31 where a planned call changes the environment (\cref{sec:results,sec:actions}); \modelx{} 7.8M raises these to 16.2 and 34.6, and \modelg{} 8.0M is 9.6 points ahead. Without the plan, \model{} leads on each of eight accounts held out in turn (\cref{sec:loao}); with it, on the 530 unseen test sessions of our larger benchmark, which adds Kubernetes workloads, \model{} leads by 12.8 points against baselines reading 13 minutes and by 6.8 against 17 hours (\cref{sec:mixed,sec:versions}).
\end{itemize}

\section{Related Work}
\label{sec:related}

\textbf{World models and self-supervised representations.}
Learning a model of the environment to plan with it goes back to Dyna \citep{sutton1991dyna}; modern instances learn latent dynamics from pixels \citep{ha2018world,hafner2025dreamerv3}, plan with learned value-equivalent models \citep{schrittwieser2020muzero,hansen2024tdmpc2}, or generate interactive environments \citep{bruce2024genie}.
Joint-embedding predictive architectures predict in representation space instead of observation space \citep{lecun2022path,assran2023ijepa,bardes2024vjepa}.
V-JEPA~2 adds an action-conditioned predictor on a frozen video encoder and plans robot motion with it \citep{assran2025vjepa2}; DINO-WM does the same on pretrained image features \citep{zhou2025dinowm}; Causal-JEPA masks the latents of whole objects \citep{cjepa2026}.
Closer to our data, Pythia learns context-conditioned latent dynamics of time series with a JEPA, without actions \citep{dai2026pythia}, and action-conditioned spatio-temporal forecasting learns the response of traffic, power and water networks to an action from simulated pairs of futures with and without it \citep{xia2026actionst}.
\model{} follows this line, with three differences forced by the domain: its tokens are entities with tabular state and not image patches, its actions are discrete API calls aimed at specific entities, and its predictions must be decoded exactly, in metric units (\cref{sec:model}).

\textbf{Diffusion and generative world models.}
Diffusion models generate data by reversing a noising process \citep{ho2020ddpm,song2021sde}.
They have become a standard way to build a world model in observation space: they simulate games and physical scenes step by step under actions \citep{alonso2024diamond,valevski2024gamengen,yang2024unisim}, and generate whole trajectories to plan with \citep{janner2022diffuser,chen2024diffusionforcing}.
For time series they give probabilistic forecasts and imputations \citep{rasul2021timegrad,tashiro2021csdi,kollovieh2023tsdiff}, and for tables, synthetic rows of mixed numeric and categorical cells \citep{kotelnikov2023tabddpm}.
\modelg{} belongs to this family.
What it generates is neither a frame nor a fixed panel of series: it is the future of an open set of typed resources, with those that appear and vanish, the platform's events and the outcome of each planned call (\cref{sec:cloudg}).

\textbf{Time-series forecasting.}
Deep forecasters trained per dataset \citep{salinas2020deepar,oreshkin2020nbeats,lim2021tft,nie2023patchtst,challu2023nhits,das2023tide,zeng2023dlinear} have been joined by pretrained foundation models that forecast unseen series zero-shot \citep{ansari2024chronos,das2024timesfm,woo2024moirai,cohen2024toto}.
Observability telemetry is singled out as a hard case, with its own model and benchmark \citep{cohen2025boom}.
Toto~2.0 scales that model up to 2.5B parameters \citep{toto2}.
The most recent models accept covariates, including values known over the horizon \citep{ansari2025chronos2,timesfm3}.
Two new benchmarks ask whether forecasters use such information.
GIFT-Eval-CTX scores forecasts given verified context about the future, with IT workloads among its series \citep{liu2026giftevalctx}; WhatIf-Bench asks whether a forecast follows an intervention on its covariates, such as a change to the cores, clock speed or memory of simulated data-center hosts \citep{ashok2026whatifbench}.
In both, the future information is supplied by the benchmark; here it is the operator's own plan, recorded with its consequences on real infrastructure.
Their training data holds no cloud physics in our sense: Chronos-2 sees cluster traces only as single series, and its multivariate data is entirely synthetic \citep{ansari2025chronos2}; Timestral is pretrained on synthetic series alone \citep{timestral2026}; and no such corpus records a control plane or the response of an environment to a call.
Being in-domain for the metrics is not enough either: Toto~2.0, whose training data is 42.5\% observability metrics \citep{toto2}, scores below Timestral and Chronos-3 here (\cref{tab:main}).
Time-series foundation models are the strongest existing tools for our task, and we compare against them at length.
They remain forecasters of a fixed set of numeric series: resources that appear or vanish, categorical state and the structure of an API call fall outside their input, and we find that, given the plan as covariates, they stay far behind on the windows a call changes (\cref{sec:actions}).

\textbf{Steering a forecast.}
Chronos-3, released as this note was being written, lets a user steer a forecast with text \citep{chronos3}: free text is rewritten into statements from a restricted vocabulary and encoded as prefix tokens, and the forecaster is trained on synthetic series into which the spikes, level shifts and trends they describe are injected.
Text steering and a \dwm{} are complementary: a plan rendered as sentences is the natural way to offer our actions to a text-steered forecaster.

\textbf{Machine learning for cloud operations.}
Learned models already drive autoscaling and resource management at scale \citep{cortez2017resource,rzadca2020autopilot}, and predict quality-of-service violations, resource needs or the effect of resource decisions in microservice applications \citep{gan2019seer,qiu2020firm,zhang2021sinan,chow2022deeprest}, usually for one application and one decision type.
Learned network simulators predict the performance of a network configuration before it is deployed \citep{rusek2020routenet,zhang2021mimicnet}, the closest precedent to a digital twin of infrastructure; they model one layer and take a configuration as input, not a sequence of control-plane calls.
Agar answers what-if questions about workloads, allocations and objectives of microservice applications by composing learned bounds on each component \citep{deshpande2026agar}, and CENTILE pretrains one telemetry model and judges it by the operational decisions it drives, noting that point-forecast error on such data saturates near a last-value baseline \citep{zhang2026centile}.
A survey of AIOps lists failure prediction, anomaly detection and root-cause analysis as separate tasks with separate models \citep{notaro2021aiops}.
Benchmarks for agents that operate clouds evaluate the agent's actions in live or emulated environments \citep{chen2025aiopslab,jha2025itbench}.
A public dataset now pairs production microservice metrics with their dependency graph and incident labels \citep{chronograph2025}; our data adds the control-plane actions.
A \dwm{} is complementary to all of these: it is a single learned simulator that a controller or an agent could query before acting.

\textbf{Structured and relational inputs.}
Deep models for tabular data embed heterogeneous numeric and categorical cells \citep{gorishniy2021revisiting}, and relational transformers attend over rows linked by keys \citep{relationaltransformer2026,relgt2025}.
A \dwm{}'s input is of this kind: typed rows, linked by the calls that name them.

\textbf{Prediction, intervention, counterfactual.}
Predicting under an action that was taken, under one that was not, and for a specific unit after the fact are three different problems \citep{pearl2009causality}.
This note evaluates the first; the second is tested on twin environments, and is the subject of our next report.

\section{Digital World Models}
\label{sec:problem}

\subsection{Definition}
\label{sec:definition}

\textbf{Environment.}
An environment (a cloud account, a cluster) is observed on a regular grid of ticks $t$, one minute apart in this work.
At tick $t$ it contains a set of resources $\mathcal{R}_t$ that changes over time.
Each resource $r$ has a type $\tau(r)$, such as a virtual machine, a database instance, a load balancer or a pod, and reports a row $x_{r,t}$ of numeric and categorical cells with a type-specific schema and missing values.
The control plane contributes two event streams: the API calls $a_t$ made on the environment during the tick, each with a name, parameters, the resources it names and an outcome; and the events $o_t$ the platform emits by itself, such as state changes and health notifications.
A context window of $C$ ticks is
$W_t = \{(x_{r,s})_{r \in \mathcal{R}_s},\, a_s,\, o_s\}_{s=t-C+1}^{t}$.

\textbf{Plan.}
A plan $\pi_{t+1:t+H}$ is the sequence of calls to be issued over the next $H$ ticks, \emph{as requested}: their names, parameters and targets, never their outcome.

\textbf{Prediction.}
A \dwm{} estimates
\begin{equation}
  p\bigl(y_{t+1:t+H} \mid W_t,\ \pi_{t+1:t+H}\bigr),
  \label{eq:dwm}
\end{equation}
where $y$ describes the future state.
At its fullest, $y$ is the future window itself: every resource's rows, the resources born and removed, the platform's events and the outcome of each planned call.
A \dwm{} may give one estimate of a summary of that future, as \model{} does, or samples of the whole of it, as \modelg{} does; how it is built, with a latent predictor or with a generative model, is left open.
Here we score the \emph{fleet state}: for each resource type and each metric, the mean over the resources of that type that report it.
We evaluate a point forecast of it, for \modelg{} the median of its samples, scored by absolute error (\cref{sec:protocol}).
Single resources are scored apart (\cref{sec:device}).
Setting $\pi$ to the calls that were in fact issued gives a \emph{plan-aware} forecast; withholding $\pi$ gives a \emph{history-only} forecast; replacing $\pi$ by an alternative gives a \emph{what-if} query, whose evaluation needs twin environments that record both alternatives (\cref{sec:data}).

\textbf{Cloud physics.}
\Cref{eq:dwm} is what we call the physics of the environment: how its future state depends on its present state and on the plan.
Part of it is exact and local: a deleted resource reports nothing more.
Part is a coupling between resources: the load of a server pulled from a pool goes to the others, and to the database behind them.
Part is timing: a launched instance reports once it has booted, and each metric arrives at its own cadence.
A \dwm{} estimates all of it from recorded environments, and what it has learned is measured on environments it has not seen, on the windows where a call changes them (\cref{sec:actions}).

Three properties separate this problem from multivariate forecasting.
The set of series is open: resources are born and removed inside a window, often because of the plan (\cref{fig:cases}).
The input is heterogeneous: metrics at different cadences, categorical state, and events with arguments.
And the object of interest is the response to an intervention, so a model must be judged on environments it has not seen and on windows where something is done to them.

\subsection{\texorpdfstring{\model{}}{cloud-1}}
\label{sec:model}

\begin{figure*}[t]
  \centering
  \resizebox{0.92\textwidth}{!}{%
  \begin{tikzpicture}[
      font=\footnotesize,
      box/.style={draw, rounded corners=2pt, align=center, inner sep=3pt, minimum height=10mm, text width=24mm},
      inp/.style={box, fill=black!5},
      core/.style={box, fill=black!12, minimum height=34mm, text width=21mm},
      pre/.style={box, fill=blue!8, minimum height=34mm, text width=21mm},
      act/.style={box, fill=orange!18},
      arr/.style={-{Stealth[length=2mm]}, semithick}]
    \node[inp] (res) at (0, 1.25) {Resources\\{\scriptsize metrics and state}};
    \node[inp] (evt) at (0, 0) {Platform events};
    \node[inp] (api) at (0,-1.25) {API calls\\{\scriptsize name, arguments, targets}};
    \node[act] (plan) at (0,-3.1) {Plan\\{\scriptsize calls of the next $H$ minutes}};
    \node[core] (tok) at (3.3, 0) {Tokens\\[2pt]{\scriptsize the resources, events and calls of the context window}};
    \node[core] (enc) at (6.3, 0) {Encoder\\[2pt]{\scriptsize transformer, pretrained without labels}};
    \node[pre] (pred) at (9.3, 0) {Predictor\\[2pt]{\scriptsize latent state of the next $H$ minutes, given the plan}};
    \node[pre] (read) at (12.3, 0) {Readout\\[2pt]{\scriptsize metric values}};
    \node[inp, text width=20mm] (out) at (15.3, 0) {Futures\\{\scriptsize fleet and per resource}};
    \draw[arr] (res.east) -- ++(0.35,0) |- ([yshift=8mm]tok.west);
    \draw[arr] (evt.east) -- (tok.west);
    \draw[arr] (api.east) -- ++(0.35,0) |- ([yshift=-8mm]tok.west);
    \draw[arr] (tok) -- (enc);
    \draw[arr] (enc) -- (pred);
    \draw[arr] (pred) -- (read);
    \draw[arr] (read) -- (out);
    \draw[arr] (plan.east) -| (pred.south);
  \end{tikzpicture}}
  \caption{\model{}, schematically. The resources, platform events and API calls of a window become tokens, which a transformer encoder, pretrained without labels, turns into a representation. A predictor forecasts the latent state of the next $H$ minutes from that representation and from the planned calls (orange), and a readout decodes it into metric values.}
  \label{fig:arch}
\end{figure*}
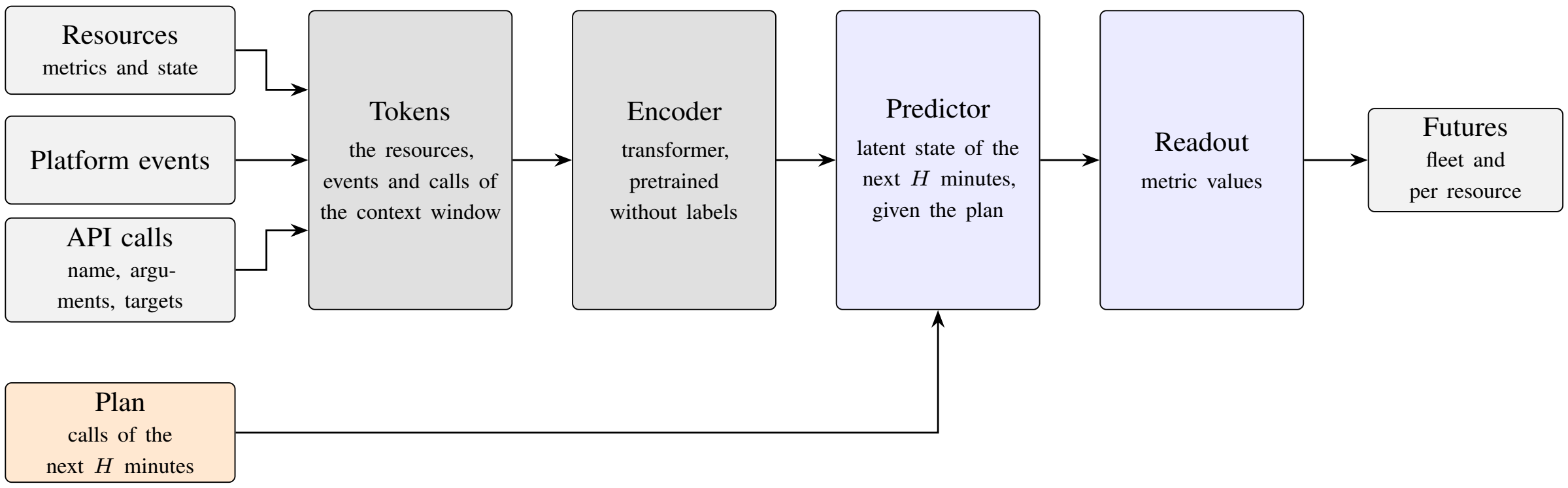

\Cref{fig:arch} gives the overview.
\model{} is proprietary: we describe it at the level needed to read the experiments, and do not detail its architecture, featurization, training objectives or hyperparameters.
We plan to release these details in a later publication.

\textbf{Entities, not series.}
A forecaster reads a panel of series; \model{} reads the things that emit them.
Each resource is a token that carries its whole state, numeric and categorical, with missing values marked, so a server that is launched or terminated is a token that appears or disappears, and no fixed panel is assumed.
The calls of the control-plane log and the platform's own events are tokens as well.
Behavior depends on hours while a window covers minutes, so the model also reads a compact summary of the hours before the window.

\textbf{A representation learned without labels.}
A transformer encoder \citep{vaswani2017attention} is pretrained on these tokens by masked self-supervision: parts of a window are hidden, and the encoder learns to predict them from the rest, as in masked language and image models \citep{devlin2019bert,he2022mae,assran2023ijepa}.
No forecast target and no label is used at this stage.

\textbf{Prediction under a plan.}
A predictor forecasts the latent state of the next $H$ minutes from the encoded context and from the planned calls, which it reads as it reads past calls, less their outcome: the fields that only the platform's answer would reveal are hidden, so nothing that happened after the forecast was issued can reach it.
A readout decodes the predicted state into metric values: the fleet state and, in the larger configuration, each resource's own metrics and whether the resource still reports.
The history-only model is the same architecture trained without the plan.

\textbf{Configurations.}
The base configuration has 1.3M trained parameters and is used in every comparison unless stated.
A larger one, \modelx{}, reads an hour of context, for 7.8M (\cref{sec:results}).
On \textsc{Mixed}, which has many more metrics to decode, the models have 11.7M to 12.6M (\cref{sec:mixed,sec:versions}).
A history-only model has about 3\% fewer parameters.
Variants of the base configuration that differ only in the context they read are named in each caption.
The base configuration read without its summary, at the identical inputs of \cref{tab:same}, has 1.2M.

\subsection{\texorpdfstring{\modelg{}}{cloud-g}}
\label{sec:cloudg}

\modelg{} is a second \dwm{}, built on a different principle.
\model{} predicts the state of the next minutes in a latent space and decodes one forecast from it; \modelg{} is a conditional diffusion model, and generates the future itself.
Given the context and the plan, it generates whole futures of the environment: each resource's metrics, the resources that appear or are removed, their lifecycle states, the events the platform emits and the answer to each planned call.
Each sample is written in the format of the recorded data, so that \model{}, or any tool that reads the recordings, reads it unchanged.

A set of samples is a distribution over futures, which serves two uses.
As a forecaster, \modelg{} is scored like every other model, on the per-element median of its samples (\cref{sec:results,sec:actions}).
As a simulator, it writes telemetry for futures that were not recorded (\cref{sec:generative}).

\modelg{} reads what \model{} reads, as tokens: the resources, events and calls of its context window, and the planned calls of the horizon.\footnote{\modelg{} never reads the answer to a planned call, but it reads the second of the minute at which each call is planned, which the evaluations of \model{} hold constant.}
It reads no history beyond that window.
It has 8.0M parameters and is trained on the same accounts as \model{}; the model trained for the longer windows of \cref{tab:same} has 10.8M.

\section{Benchmark and Protocol}
\label{sec:experiments}

\subsection{Data}
\label{sec:data}

Public telemetry records what happened, rarely the action that caused it, and we know of no public dataset that pairs a control-plane log with the metrics of the resources its calls touched.
We therefore record our own.
A workload generator runs scenarios on real cloud infrastructure: it builds environments, drives them with load that varies, and acts on them as an operator would, through the platform's API.
Only the workload and the operator are scripted: the metrics, platform events and API calls are those the platform itself reports, collected on a one-minute grid.
We report on two benchmarks recorded this way, \textsc{Aws} and \textsc{Mixed} (\cref{tab:data}).

\begin{table}[t]
\caption{The two benchmarks. A row is one resource's report or one event in one minute. Test windows are at $13{\rightarrow}12$; action windows are those whose horizon holds a state-changing call (\cref{sec:actions}).}
\label{tab:data}
\centering\small
\setlength{\tabcolsep}{4pt}
\begin{tabular}{lll}
\toprule
 & \textsc{Aws} & \textsc{Mixed} \\
\midrule
Platforms             & AWS                & AWS and Kubernetes \\
Control-plane log     & CloudTrail         & CloudTrail, audit log \\
AWS accounts          & 8                  & 25 \\
Sessions              & \na                & 2,255 \\
Held out for testing  & one account        & 530 sessions \\
Training rows         & 18.9M              & 37.4M \\
Test windows          & 3,219              & 2,308 \\
\quad of which action & 250                & 239 \\
Period                & Sept.--Oct.\ 2026  & Sept.--Nov.\ 2026 \\
\bottomrule
\end{tabular}
\end{table}

\textbf{\textsc{Aws}.}
Eight AWS accounts, A to H, run the same workload generator for two months (September and October 2026).
Six are used for training, one for validation and one, account A, for testing.
Account A is never seen in training, and \cref{sec:loao} holds out each of the eight accounts in turn.
Resources are virtual machines (EC2), managed databases (RDS), load balancers and their target groups (the pools of servers a load balancer sends traffic to), with their CloudWatch metrics; the control-plane log is CloudTrail, and platform events come from EventBridge.

These resources come and go, which sets this data apart from a forecasting benchmark, a fixed panel of series that run from its first row to its last.
Over the two months account A sees 1,284 different servers, 150 databases and 144 load balancers; a resource lives seven hours at the median and the longest-lived two days, and the account never holds more than 26 servers at once.
The fleet state we score (\cref{sec:problem}) is the one panel that stays defined as they turn over, and it is what the baselines read; we also score \modelx{} on each resource's own series (\cref{sec:device}).

The eight accounts run the same generator over the same two months, so a held-out account is a new environment of known kinds, not a new application or a later period.

\textbf{\textsc{Mixed}.}
The second benchmark keeps the recordings of the eight \textsc{Aws} accounts, extended to mid-November and all in training, and adds 2,255 shorter sessions recorded in October and November 2026 in 17 further AWS accounts, 25 in all: Kubernetes sessions of a microservice shop, and AWS sessions of two workloads.
A \emph{session} is one run of a scenario on its own environment; many last under an hour.
On Kubernetes the resources are pods, deployments, nodes and services; the control-plane log is the cluster's audit log, and platform events are the cluster's events.
The new sessions are split into training (1,526), validation (199) and test (530): four scenario types are held out for test, and the other sessions are assigned at random.
Every test session is a run the models have never seen, on accounts and days that training has seen; \textsc{Aws} is the benchmark that holds out a whole account.

\textbf{Twin runs.}
Two further AWS accounts hold \emph{twin} runs, used only for evaluation: environments forked from a common prefix that then receive the same action twice (A/A) or different actions (A/B).
A/A twins measure the noise of the system itself: how much two real runs of one plan differ.
This measure is the yardstick for the spread of \modelg{}'s samples (\cref{sec:generative}) and the bar a difference between two actions must clear.
Forecasts on A/B twins are the subject of our next report.

\textbf{Builds.}
Each benchmark is the latest \emph{build} of its data.
Both went through an earlier, smaller build; \cref{sec:versions} reports the lead on each.

\subsection{Protocol}
\label{sec:protocol}

\textbf{Task.}
Forecast the fleet state over the next $H$ minutes.
A geometry $C{\rightarrow}H$ is a context of $C$ minutes and a horizon of $H$; we report $13{\rightarrow}12$, $60{\rightarrow}12$ and $36{\rightarrow}36$.
\model{} reads $C$ minutes (\modelx{} 60), plus a coarse summary of the hours before, except in the identical-input comparison (\cref{sec:same}).
Twelve minutes is enough to add capacity, shift traffic or roll a change back.
On \textsc{Aws} the $13{\rightarrow}12$ geometry has 3,219 test windows and 2.46M scored values.

\textbf{Metric.}
Skill is the share of a copy-last forecast's absolute error that a model removes:
\begin{equation}
  \text{skill}(\hat y) = 100\left(1 - \frac{\sum_i |\hat y_i - y_i|}{\sum_i |y^{\text{last}}_i - y_i|}\right),
  \label{eq:skill}
\end{equation}
where $i$ runs over every scored value (window, series, minute) and errors are summed before the ratio is taken.
A series is one metric of one resource type, averaged over the resources that report it, in the normalized units of the dataset; $y^{\text{last}}$ is its last value observed before the forecast.
Copy-last scores 0 and a perfect forecast 100.
Because the reference moves with the windows, skill compares across protocols better than absolute error, as scaled errors do \citep{hyndman2006another}.
Leads are computed before rounding.

\textbf{Same rows, same inputs.}
Every model in a table is scored on identical rows, unless marked.
Unless stated, a baseline reads the same context length as \model{}; because long context is where foundation models are strongest, we also give them 1,024 minutes (17 hours).
Every model that accepts covariates is offered the plan, as per-minute counts of the planned calls over the horizon, and the past calls as past covariates.
The plan is every write call recorded over the horizon, whatever its caller.
On the test account 86\% of these calls are background storage writes, and at least 0.6\% are issued by the platform itself, such as the removal of a deleted database's network interfaces; removing those network-interface calls changes \model{}'s skill by less than 0.02 points.
\model{} numbers are means of the skills of three training seeds.

\textbf{Baselines.}
The battery holds 29 forecasting models, run in more than 50 configurations: with and without the plan, with 13 minutes and 17 hours of history, at default settings and tuned (\cref{tab:full}).
Zero-shot foundation models (19 checkpoints, 18 of which accept covariates): Timestral in four sizes \citep{timestral2026}, Chronos-2 \citep{ansari2025chronos2}, Chronos-3 in its five sizes \citep{chronos3}, Toto~2.0 in three of its sizes \citep{toto2}, $t_0$ in three variants \citep{t0model2026}, Moirai~1.1 \citep{woo2024moirai}, TimesFM~2.5 \citep{das2024timesfm,timesfm25} and TiRex \citep{tirex2025}.
Fine-tuned foundation models: Chronos-2, Toto~2.0 and TimesFM~2.5, fully fine-tuned on our training accounts.
Deep models trained on our training accounts with NeuralForecast \citep{olivares2022neuralforecast}: N-BEATS, N-HiTS, TFT, PatchTST, TiDE, DeepAR and DLinear, at default settings and tuned (20 trials each, selected on the validation account).
Naive references (the context mean, the training median) complete the battery.
We list the strongest model of each family; \cref{tab:arch} compares the models by what they are and what they read.
Chronos-3 appeared after the rest of the battery was run.
We scored its five checkpoints (25M, 46M, 156M, 473M and 1.5B parameters) on the rows of \cref{tab:main,tab:actions} with 17 hours of history, and two of them at identical inputs (\cref{tab:same}), with the calls given as covariates, not as text.
TimesFM-3 \citep{timesfm3} is not in the battery.

\textbf{Uncertainty.}
Differences carry 95\% intervals from a paired block bootstrap over days, or over a session's days on \textsc{Mixed} (2,000 draws; \cref{app:details}).

\textbf{Selection.}
Configurations were developed against account A, the test account of every \textsc{Aws} table except \cref{tab:loao}; the seven other accounts were not used to choose them.

\textbf{Public benchmarks.}
GIFT-Eval, fev-bench, TIME and BOOM \citep{aksu2024gifteval,shchur2025fevbench,qiao2026time,cohen2025boom} hold numeric series without the resources, events and actions that a \dwm{} reads, and they score models zero-shot on data never seen in training.
\model{} cannot be scored on them as they stand, and the question they ask is not the one asked here.
We instead bring the foundation models to data where actions are recorded, under the protocol above.

\section{Experimental Results}
\label{sec:allresults}

\subsection{Forecasting a held-out environment}
\label{sec:results}

\begin{table}[tp]
  \caption{\textsc{Aws}, $13{\rightarrow}12$, held-out account: skill (\cref{eq:skill}) on 3,219 windows, identical rows. Baselines read 13 minutes or 17 hours of history; \model{} reads 13 minutes and a coarse 8-hour summary. Plan: the model is given the calls of the horizon. Full list in \cref{tab:full}.}
  \label{tab:main}
  \begin{center}
    \begin{small}
      \setlength{\tabcolsep}{4pt}
      \begin{tabular}{lrlrr}
        \toprule
        Model & Size & Calls & 13 min & 17 h \\
        \midrule
        \modelx{}$^\S$ & 7.8M & plan & \multicolumn{2}{c}{\textbf{57.4}} \\
        \modelx{}$^\S$ & 7.6M & none & \multicolumn{2}{c}{54.4} \\
        \model{} & 1.3M & plan & \multicolumn{2}{c}{52.5} \\
        \model{} & 1.3M & none & \multicolumn{2}{c}{48.3} \\
        \modelg{}$^\parallel$ & 8.0M & plan & 50.8 & \na \\
        \modelg{} & 8.0M & none & 45.1 & \na \\
        \midrule
        \multicolumn{5}{l}{\emph{Foundation models, zero-shot}} \\
        Chronos-3$^\ast$ & 473M & plan & \na & 41.2 \\
        Timestral$^\ast$ & 209M & plan & 8.4 & 39.8 \\
        Toto 2.0$^{\ast\dagger}$ & 2.5B & plan & 3.2 & 33.1 \\
        Chronos-2$^\ast$ & 119M & plan & 6.6 & 27.9 \\
        TiRex & 35M & none & 13.4 & 25.0 \\
        $t_0$-gamma$^\ast$ & 256M & plan & 2.6 & 24.8 \\
        TimesFM 2.5 & 231M & none & 13.6 & 22.4 \\
        TimesFM 2.5 & 231M & plan & $-3.7$ & 13.7 \\
        \midrule
        \multicolumn{5}{l}{\emph{Foundation models, fine-tuned on our data}$^\P$} \\
        Chronos-2 & 119M & plan & \na & 37.7 \\
        Toto 2.0 & 313M & past calls & \na & 32.0 \\
        TimesFM 2.5 & 231M & plan & \na & 17.6 \\
        \midrule
        \multicolumn{5}{l}{\emph{Deep models trained on our data}} \\
        TFT & 3.9M & plan & 3.4 & \na \\
        N-HiTS & 2.9M & plan & $-2.8$ & \na \\
        N-BEATS, tuned$^\ddagger$ & & none & 26.8 & \na \\
        N-HiTS, tuned$^\ddagger$ & & none & 26.4 & \na \\
        TFT, tuned$^\ddagger$ & & none & 21.8 & \na \\
        \midrule
        Hindsight level oracle & & & \multicolumn{2}{c}{46.2} \\
        \bottomrule
      \end{tabular}
    \end{small}
  \end{center}
  \tabnotes{$^\S$Reads 60 minutes and a 6-hour summary (\cref{sec:model}). $^\parallel$Median of its samples, on 99.98\% of the rows; also reads the second of the minute at which each call is planned (\cref{sec:cloudg}). $^\ast$Reads every series of the account jointly. $^\dagger$Reads covariates in 32-minute patches, so a 12-minute plan does not reach its forecast. $^\P$Scored on 99\% of the rows. $^\ddagger$Scored on slightly different windows, where \model{} scores 50.5 with the plan and 45.8 without. \na: not run. Size: trained parameters for \model{} and the deep models (not recorded for the tuned ones), published checkpoints for foundation models.}
\end{table}

\Cref{tab:main} gives the $13{\rightarrow}12$ results, with the foundation models in the setting that suits them best: 17 hours of history, where \model{} reads 13 minutes and a coarse summary and \modelg{} 13 minutes alone.
The best baseline is Chronos-3 473M given the same calls and those 17 hours, at 41.2, ahead of its 1.5B and 156M sizes (40.5 and 40.2) and Timestral 209M (39.8).
With the plan, the base \model{} 1.3M scores 52.5, a lead of $+11.3$ $[9.7, 13.0]$ for a model about 360 times smaller; without the plan it scores 48.3, still $+7.1$ $[5.4, 8.9]$ ahead of that plan-aware baseline.
The larger \modelx{} 7.8M, still 60 times smaller than that baseline, scores 57.4 with the plan and 54.4 without, leads of $+16.2$ $[14.6, 17.9]$ and $+13.3$ $[11.4, 15.2]$, and $+18.1$ $[16.1, 20.1]$ with the plan at $60{\rightarrow}12$ (\cref{tab:versions}).
\modelg{} 8.0M, with no history beyond 13 minutes, scores 50.8 with the plan: $+9.6$ $[8.2, 11.2]$ over that baseline, which reads almost 80 times as much history, and within two points of \model{}.
With the plan withheld it scores 45.1: $+6.7$ $[5.2, 8.2]$ over the best baseline not given the plan, and still $+3.9$ $[2.2, 5.7]$ ahead of the best baseline given it and 17 hours.
The plan is worth $+5.7$ $[4.9, 6.6]$ points to \modelg{}.
Retrained with each of the eight accounts held out in turn, \model{} without the plan leads the best single-series foundation model given 17 hours on every account, by 12.5 to 14.7 points (\cref{sec:loao}).
A predictive and a generative \dwm{}, built on different principles, both lead every foundation model by a wide margin, while models trained or fine-tuned on the same data and plans stay far behind (below): the lead comes from how a \dwm{} is built to read an environment, not from the data alone.

\textbf{Size.}
Within a family, given the calls and 17 hours, skill rises with size (\cref{fig:teaser}): by 10.4 points over Timestral's 40-fold range and by 4.5 over Toto~2.0's 110-fold range, while Chronos-3 peaks at 473M and scores 0.7 less at 1.5B.
Across families, size does not order the models: the largest, Toto~2.0 2.5B, scores 33.1, below Timestral 209M at 39.8, and the smallest, Timestral 5.2M, four times the size of \model{}, scores 23 points below it.
Nor does size explain \model{}'s lead.
Making it wider or deeper moves its skill by less than a point, while each doubling of the training accounts adds about two (\cref{sec:ablations}); the 4.9 points that \modelx{} adds come from an hour of context and a larger model together.
On this data, what a model reads and the environments it learns from matter more than its size.
The models are sized for different jobs: a foundation model to forecast series from any domain, \model{} to the data it has, 18.9M rows from one family of workloads.
We expect a \dwm{} trained on more, and more varied, environments to be larger; \cref{app:size} gives an order of magnitude.
On \textsc{Mixed}, the best baseline, Chronos-3 473M, is about 38 times larger than \model{} 12.6M (see \cref{tab:mixed}).
In 32-bit floats, the weights of \model{} take 5\,MB and those of \modelx{} 31\,MB, against 1.9\,GB for Chronos-3 473M.

\textbf{Cost.}
On one A10G GPU, one forecast of the account with its calls takes 21 milliseconds for \model{} and 48 for \modelx{}, against 0.7 to 5.2 seconds for the strongest baselines, in under a twentieth of their memory; \modelg{} takes 2.3 seconds for all its samples (\cref{tab:cost}).

\begin{table}[t]
  \caption{Cost of one forecast of the held-out account's next 12 minutes on one A10G GPU, in single precision: median and 90th-percentile time over 300 test windows, and peak memory. \model{} runs compiled, the others uncompiled; \modelg{}'s time covers all its samples, and the baselines read 17 hours.}
  \label{tab:cost}
  \begin{center}
    \begin{small}
      \begin{tabular}{lrrr}
        \toprule
        & \multicolumn{2}{c}{Time (ms)} & Memory \\
        \cmidrule(lr){2-3}
        Model & median & p90 & (MiB) \\
        \midrule
        \model{} 1.3M & \textbf{21} & \textbf{23} & \textbf{26} \\
        \modelx{} 7.8M & 48 & 60 & 56 \\
        \modelg{} 8.0M & 2,260 & 2,844 & 937 \\
        Timestral 209M & 683 & 683 & 1,219 \\
        Toto 2.0 2.5B & 1,674 & 1,675 & 10,296 \\
        Chronos-3 473M & 5,195 & 5,210 & 3,776 \\
        \bottomrule
      \end{tabular}
    \end{small}
  \end{center}
  \vskip -0.1in
\end{table}

\textbf{Short history.}
With 13 minutes of history no foundation model we ran there exceeds 13.6, and none given the plan exceeds 8.4: zero-shot models need long context to locate a series' regime.
\modelg{} reads those same 13 minutes and scores 50.8.
For \model{}, which also reads an 8-hour summary, the equal-input comparison is \cref{tab:same}, where it scores 1.8 to 2 times the best baseline.

\textbf{Fine-tuning.}
Fine-tuning on our training accounts does not close the gap.
The best fine-tuned model, Chronos-2 given the plan, reaches 37.7, 14.8 points below \model{} and 13.1 below \modelg{}; without covariates the fine-tuned models score between 28.8 and 33.9 (\cref{app:full}).

\textbf{Deep models trained on the same data.}
Deep forecasters trained on our accounts stay further behind.
Tuned per-series models reach 26.8 at best with 13 minutes of history, far above their default scores without the plan (TFT 5.1, N-HiTS $-4.5$), and remain 19 points behind the history-only \model{} on their windows.
They were tuned without the plan, and only at 13 minutes.

\textbf{Above the level oracle.}
The last row is a hindsight forecaster that knows, for each series and window, the exact median of its 12 target minutes, the best constant forecast under absolute error.
It scores 46.2.
\model{} exceeds it: it forecasts the shape of the next minutes, not only their level.

\subsection{Identical inputs}
\label{sec:same}

\begin{table}[t]
  \caption{\textsc{Aws}, identical input for every model: same rows, same context length, no summary, and the same calls offered (as counts) to every model that accepts covariates. \model{} is the base configuration reading the plain context (1.24M trained parameters with the plan, 1.20M without), and \modelg{} the model trained for these windows (10.8M). Lead over the best baseline, with a 95\% interval. Chronos-3 was run at these inputs in its 156M and 473M sizes.}
  \label{tab:same}
  \begin{center}
    \begin{small}
      \begin{tabular}{lrr}
        \toprule
        & $60{\rightarrow}12$ & $36{\rightarrow}36$ \\
        \midrule
        \model{} 1.2M, plan & \textbf{49.4} & \textbf{52.8} \\
        \model{} 1.2M, no plan & 44.8 & 45.9 \\
        \modelg{} 10.8M$^\parallel$, plan & 42.4 & 51.7 \\
        Chronos-3 156M$^\ast$, plan & 25.3 & 29.5 \\
        Chronos-3 473M$^\ast$, plan & 25.1 & 29.4 \\
        Toto 2.0 2.5B$^\ast$, plan & 25.1 & 25.2 \\
        Timestral 209M$^\ast$, plan & 22.1 & 24.9 \\
        \midrule
        Lead, plan & $+24.1$ & $+23.3$ \\
        & $[20.7, 27.4]$ & $[21.0, 25.5]$ \\
        \bottomrule
      \end{tabular}
    \end{small}
  \end{center}
  \tabnotes{$^\ast$Reads every series of the account jointly. $^\parallel$Median of its samples, on 99.98\% of the rows; also reads the second of the minute at which each call is planned.}
\end{table}

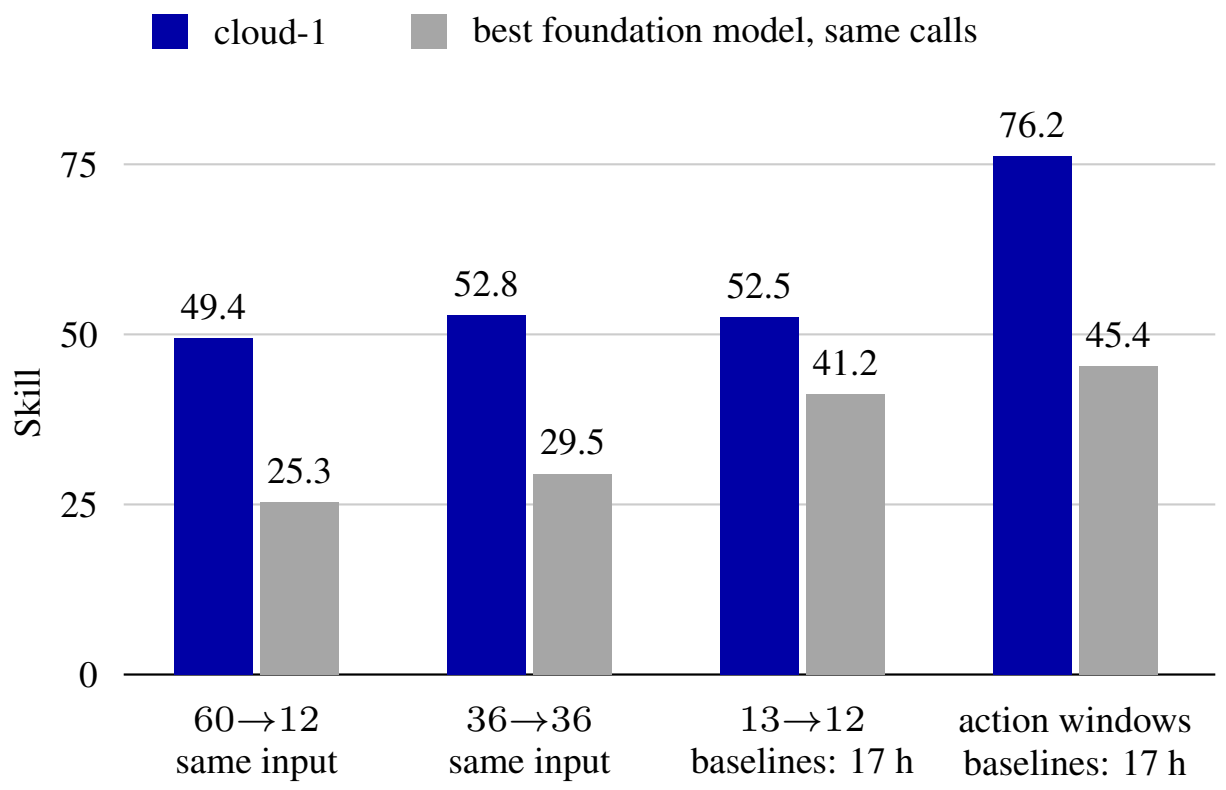
\begin{figure}[t]
  \centering
  \begin{tikzpicture}[x=0.95cm, y=0.045cm, font=\scriptsize]
    \foreach \v in {0,25,50,75} {
      \draw[black!20] (0,\v) -- (7.6,\v);
      \node[anchor=east] at (-0.05,\v) {\v};
    }
    \draw (0,0) -- (7.6,0);
    \node[rotate=90, anchor=south] at (-0.45,40) {Skill};
    \foreach \x/\a/\b in {0.35/49.4/25.3, 2.25/52.8/29.5, 4.15/52.5/41.2, 6.05/76.2/45.4} {
      \fill[blue!65!black] (\x,0) rectangle ++(0.55,\a);
      \fill[black!35] (\x+0.6,0) rectangle ++(0.55,\b);
      \node[anchor=south] at (\x+0.275,\a) {\a};
      \node[anchor=south] at (\x+0.875,\b) {\b};
    }
    \node[anchor=north, align=center] at (0.925,-2) {$60{\rightarrow}12$\\same input};
    \node[anchor=north, align=center] at (2.825,-2) {$36{\rightarrow}36$\\same input};
    \node[anchor=north, align=center] at (4.725,-2) {$13{\rightarrow}12$\\baselines: 17 h};
    \node[anchor=north, align=center] at (6.625,-2) {action windows\\baselines: 17 h};
    \fill[blue!65!black] (0.2,92) rectangle ++(0.25,5);
    \node[anchor=west] at (0.5,94.5) {\model{}};
    \fill[black!35] (2.0,92) rectangle ++(0.25,5);
    \node[anchor=west] at (2.3,94.5) {best foundation model, same calls};
  \end{tikzpicture}
  \caption{Skill on the held-out \textsc{Aws} account, every model given the planned calls (as counts for the baselines). The base \model{} against the best foundation model in each setting: with the same input, then with the baselines given 17 hours of history against 13 minutes and a coarse summary for \model{} (\cref{tab:same,tab:main,tab:actions}).}
  \label{fig:bars}
\end{figure}

In \cref{tab:main} no baseline reads exactly what \model{} reads: foundation models read less or far more, and none reads a coarse summary.
\Cref{tab:same} removes the difference: at $60{\rightarrow}12$ and $36{\rightarrow}36$, \model{} reads the plain context with no summary, and every foundation model reads the same minutes and is offered the same calls.
\model{} scores 1.95 and 1.79 times the best of them, Chronos-3 156M, with leads of $+24.1$ $[20.7, 27.4]$ and $+23.3$ $[21.0, 25.5]$ points.
\Cref{fig:bars} sets these leads beside those with 17 hours of history and on the action windows.
Giving the baselines 17 times as much history narrows the gap but does not close it: against Timestral, the best baseline run with 17 hours at $60{\rightarrow}12$, the lead is $+10.3$ $[8.0, 12.4]$.
\modelg{} reads the same context and scores 42.4 and 51.7: $+17.1$ $[13.2, 20.9]$ and $+22.1$ $[20.0, 24.2]$ over the best baseline, and about a point from \model{} at $36{\rightarrow}36$.

\subsection{Predicting the consequences of actions}
\label{sec:actions}

\begin{table}[t]
  \caption{\textsc{Aws}, $13{\rightarrow}12$: skill on the 250 test windows of \cref{tab:main} whose horizon holds a state-changing call (17 kinds, \cref{app:details}). Every model is given the calls as requested, the foundation models as counts. Foundation models read 17 hours, jointly over the account's series. Brackets: 95\% intervals from a bootstrap over days.}
  \label{tab:actions}
  \begin{center}
    \begin{small}
      \begin{tabular}{lr}
        \toprule
        Model & Skill \\
        \midrule
        \modelx{} 7.8M & \textbf{80.0} \\
        \modelg{} 8.0M$^\parallel$ & \textbf{80.4} \\
        \model{} 1.3M & 76.2 $[74.0, 78.1]$ \\
        Timestral 209M & 45.4 $[40.0, 50.1]$ \\
        Chronos-3 473M & 44.2 \\
        Chronos-2 119M & 29.1 \\
        Toto 2.0 2.5B & 25.4 \\
        $t_0$-gamma 256M & 24.6 \\
        \bottomrule
      \end{tabular}
    \end{small}
  \end{center}
  \vskip -0.1in
  \tabnotes{$^\parallel$Median of its samples; also reads the second of the minute at which each call is planned (\cref{sec:cloudg}). It is level with \modelx{}: a difference of $0.4$ $[-0.3, 1.2]$.}
\end{table}

\begin{figure*}[t]
  \centering
  \begin{tikzpicture}
    \begin{groupplot}[
        group style={group size=3 by 1, horizontal sep=1.25cm},
        width=0.355\textwidth, height=4.2cm,
        xmin=-3, xmax=37, xtick={0,10,20,30}, xticklabels={13:00,13:10,13:20,13:30},
        tick label style={font=\scriptsize}, title style={font=\footnotesize},
        axis lines=left, enlarge y limits=false,
        legend cell align=left, reverse legend, legend columns=4,
        legend style={font=\scriptsize, draw=none, /tikz/every even column/.append style={column sep=10pt}},
      ]
      \input{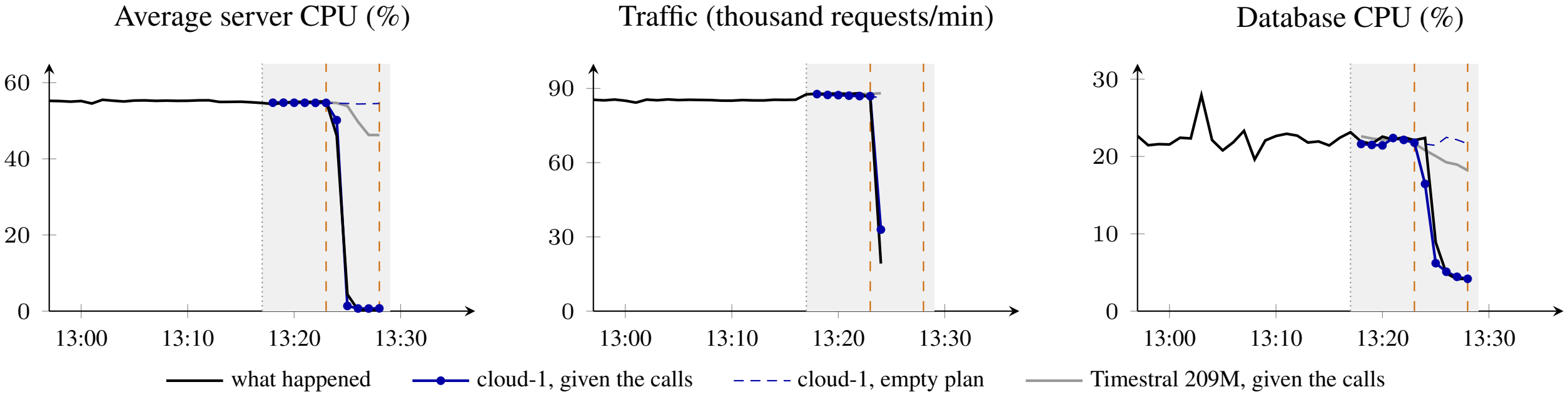}
    \end{groupplot}
  \end{tikzpicture}\\[-1pt]
  \pgfplotslegendfromname{teardownlegend}
  \caption{A teardown under load on the held-out \textsc{Aws} account (10 September 2026, UTC). At 13:17 (dotted line) each model forecasts the next 12 minutes (shaded). The plan removes eight servers from their load balancer and stops them from 13:23, then deletes the database at 13:28 (orange dashed lines). Given those calls as requested, \model{} forecasts server CPU and traffic falling at 13:24, and database CPU falling with the traffic, four minutes before the database is deleted, as happened. The same model given an empty plan, and Timestral 209M given the calls as counts with 17 hours of history, forecast the plateau. Traffic stops being reported once the servers are removed. Curves are means over the resources of a type; \model{} is the mean of three seeds.}
  \label{fig:teardown}
\end{figure*}

\begin{figure*}[t]
  \centering
  \begin{tikzpicture}
    \begin{groupplot}[
        group style={group size=3 by 2, horizontal sep=1.25cm, vertical sep=1.55cm},
        width=0.355\textwidth, height=3.8cm,
        xmin=-14, xmax=13.5, xtick={-10,0,10},
        tick label style={font=\scriptsize}, title style={font=\footnotesize},
        axis lines=left, enlarge y limits=false,
      ]
      \input{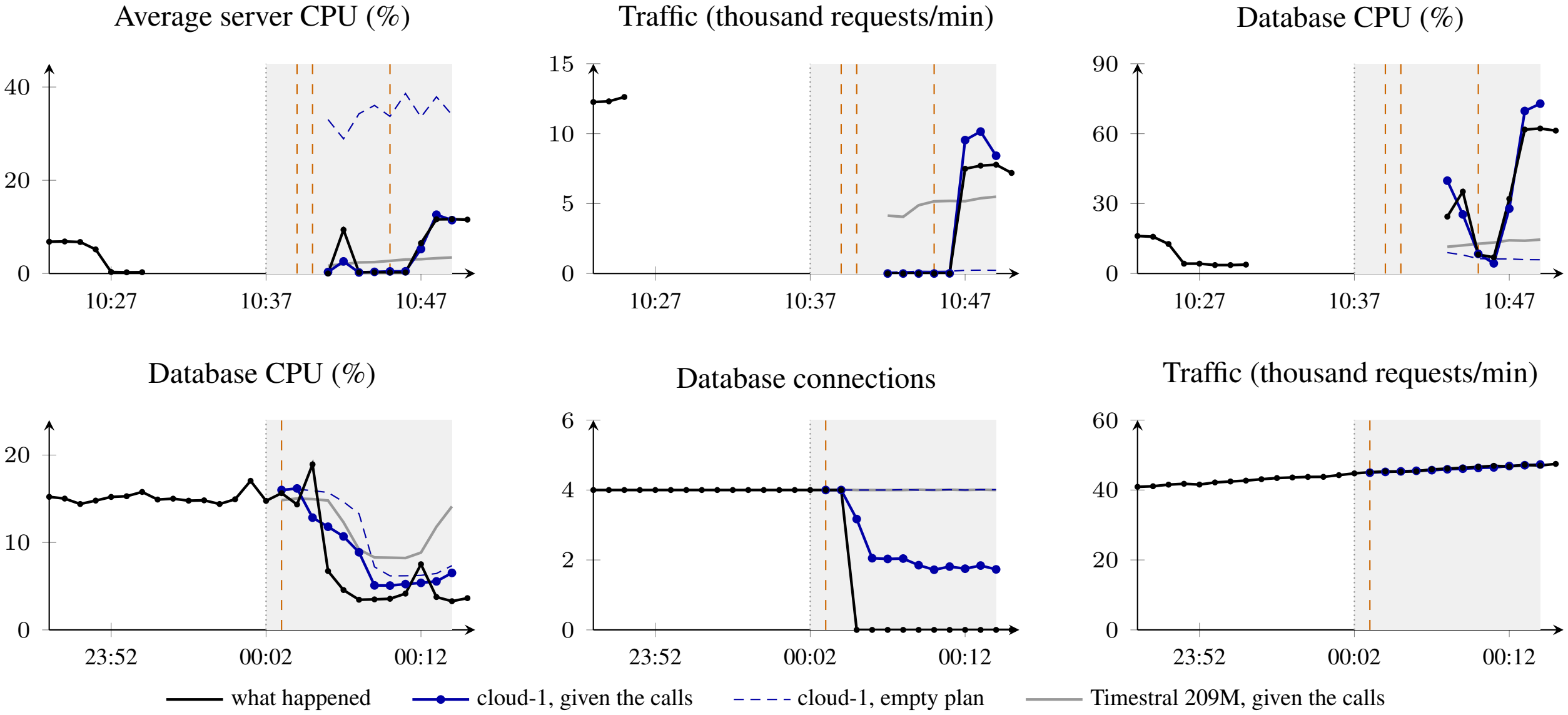}
    \end{groupplot}
  \end{tikzpicture}\\[-1pt]
  \pgfplotslegendfromname{teardownlegend}
  \caption{Two more windows of the held-out account, drawn as \cref{fig:teardown}: the forecast is issued at the dotted line for the shaded minutes, and orange lines mark planned calls. \emph{Top, a build (4 October).} The plan creates a network, a database and a load balancer (10:39), launches three servers (10:40) and a fourth (10:45). \model{} forecasts idle servers, then traffic at 10:47 and the database under load a minute later, as happened; it scores 89.6 on the window. Timestral, given the calls, carries on from the load balancer that was just deleted. Nothing is drawn where a series does not report. \emph{Bottom, a database reboot (23 October), a miss.} The reboot at 00:03 drops the application's four connections, which do not return, and database CPU falls at 00:06 while traffic continues. Given the call, \model{} lowers its forecast too little: database CPU reaches its new level three minutes late and about two connections are kept. Its three seeds score 49, $-34$ and $-35$ on this window, Timestral $-23$.}
  \label{fig:cases}
\end{figure*}

\begin{table}[t]
  \caption{The 250 action windows of \cref{tab:actions} by kind of change (defined in \cref{app:details}): skill of our three models and of the two best baselines, each given the plan. Error: share of the action windows' copy-last error.}
  \label{tab:phases}
  \begin{center}
    \begin{small}
      \setlength{\tabcolsep}{2.5pt}
      \begin{tabular}{lrrrrrrr}
        \toprule
        Kind & Win. & Error & c-1 & c-1+ & c-g & Tim. & Chr. \\
        \midrule
        Teardown & 112 & 33\% & 67.9 & \textbf{70.6} & 68.4 & 26.9 & 32.5 \\
        Build & 91 & 36\% & 77.7 & 82.7 & \textbf{85.3} & 49.6 & 38.8 \\
        Bring-up & 29 & 28\% & 86.2 & 89.1 & \textbf{90.2} & 62.5 & 65.4 \\
        Database reboot & 11 & 2\% & 32.2 & \textbf{47.9} & 40.5 & 14.7 & 20.9 \\
        \bottomrule
      \end{tabular}
    \end{small}
  \end{center}
  \tabnotes{c-1: \model{}. c-1+: \modelx{}. c-g: \modelg{}, which reads slightly more of the plan (\cref{sec:cloudg}). Tim.: Timestral 209M. Chr.: Chronos-3 473M. Seven windows (1\% of the error) fit no kind.}
\end{table}

Average skill is dominated by quiet minutes; a world model should be judged on the minutes where something is done to the environment.
That is where cloud physics shows: what a call does, to which resources, and when.

\textbf{Action windows.}
In 250 of the 3,219 test windows a planned call changes the account: instances are stopped, a database is deleted, servers are pulled from a load balancer.
On these windows (\cref{tab:actions}) \model{} scores 76.2 and the best baseline, Timestral 209M given the same calls and 17 hours of history, 45.4: a lead of $+30.8$ $[26.7, 35.6]$; Chronos-3 473M follows at 44.2.
The calls are worth $+17.4$ $[13.3, 21.8]$ points to \model{} on these windows, $+20.9$ $[17.4, 25.0]$ to \modelg{}, and 13.1 to Timestral over its past calls.
\modelx{} scores 80.0, a lead of $+34.6$ $[30.6, 39.3]$ over Timestral.
\modelg{} scores 80.4, level with \modelx{} and $4.2$ $[3.0, 5.5]$ above \model{}; it reads slightly more of the plan (\cref{sec:cloudg}).

\textbf{By kind of change.}
\Cref{tab:phases} splits these windows by what the plan does.
In a \emph{teardown}, servers under load are pulled from their load balancer and stopped (\cref{fig:teardown}).
Nothing in the past announces it: the decision is the operator's, and the plan is the only place where it is written.
Given the plan, \model{} scores 67.9, \modelx{} 70.6 and \modelg{} 68.4; the baselines, which receive it as counts, 26.9 and 32.5.
In a \emph{build}, a new environment is created; in a \emph{bring-up}, a last server joins an environment built minutes before.
There the change is already under way in the context (our scenarios rebuild an environment after tearing one down), and every model does better: \model{} scores 77.7 and 86.2, \modelg{} 85.3 and 90.2, the baselines 39 to 65.
Database reboots are rare, 11 windows that carry 2\% of the error, and the hardest kind for every model; \modelx{} scores 47.9 there, against 20.9 for the best of the two baselines.
\Cref{fig:cases} shows a build and a reboot.

\textbf{What the plan is worth to \model{}.}
The plan adds 4.2 points at $13{\rightarrow}12$, 4.6 at $60{\rightarrow}12$ and 6.9 at $36{\rightarrow}36$ (\cref{tab:main,tab:same}).
At $13{\rightarrow}12$ the whole gain comes from the 7.8\% of windows where a state-changing call lands: 17.4 points there and $-0.2$ elsewhere, although background writes make up most of the plan.
The same holds for the base model on \textsc{Mixed} ($+3.3$ on its action windows, 0.0 elsewhere; \cref{tab:versions}) and for the latest configuration on the earlier \textsc{Mixed} build ($+4.9$ and $+0.5$).
For \modelx{} the plan adds $+3.0$ $[2.2, 3.8]$ on all windows of \cref{tab:main}: 8.9 on the action windows and 1.0 elsewhere.

\textbf{What it is worth to the baselines.}
Read jointly over the account's series, the plan adds 3.6 points to Timestral 209M over its past calls alone (36.2 to 39.8; 4.3 over no calls, \cref{tab:full}), and 13.1 on the action windows; it adds 2.2 to 2.8 points to the five Chronos-3 sizes over no calls, and 8.3 to 10.3 on the action windows.
It adds about a point or less to the other zero-shot models, and lowers TimesFM~2.5 and TFT.
At the inputs of \cref{tab:same}, it moves Chronos-3 by half a point or less.
We give baselines per-minute counts because their interfaces take numeric covariates.
Richer encodings, such as one channel per call type mapped to the series it targets, are possible and untested here.
They could not explain the main lead: without any plan, both \dwm{}s already lead every baseline given one (\cref{sec:results}).

\textbf{Editing the plan.}
Emptying the plan at inference, an input the model never saw in training, costs the plan-aware model 11.7 points on all windows of \cref{tab:main} and 44.1 on its action windows; removing only the background storage writes costs about one point.
This measures how much the forecast relies on the plan, not whether its counterfactuals are right, which needs twin environments (\cref{sec:data}).
\Cref{fig:teardown} shows one such window, forecast with its plan and with an empty one: before the forecast, server CPU and traffic are flat and the only calls are background writes.

\subsection{Kubernetes and AWS together}
\label{sec:mixed}

\begin{table*}[t]
  \caption{\textsc{Mixed}, $13{\rightarrow}12$: skill on the 329,704 test series-windows shared by all models, overall and split by resource type into Kubernetes (K8s) and AWS. Baselines read 13 minutes or 17 hours of history; \model{} reads 13 minutes and a 6-hour summary in both. Leads, with 95\% intervals, are over the best baseline of each column given the same calls: the plan row against baselines given the plan, the no-plan row against those not given it. At 13 minutes the fine-tuned baselines were not run, so the leads there are over the zero-shot ones.}
  \label{tab:mixed}
  \begin{center}
    \begin{footnotesize}
      \setlength{\tabcolsep}{3pt}
      \begin{tabular}{llrrrrrr}
        \toprule
        & & \multicolumn{3}{c}{13 min} & \multicolumn{3}{c}{17 h} \\
        \cmidrule(lr){3-5}\cmidrule(lr){6-8}
        Model & Calls & All & K8s & AWS & All & K8s & AWS \\
        \midrule
        \model{} 12.6M & plan & \textbf{36.6} & \textbf{36.9} & \textbf{35.8} & \textbf{36.6} & \textbf{36.9} & \textbf{35.8} \\
        \model{} 12.4M & none & 34.7 & 35.4 & 32.6 & 34.7 & 35.4 & 32.6 \\
        \midrule
        \multicolumn{8}{l}{\emph{Foundation models, zero-shot}} \\
        Chronos-3 473M$^{\ast}$ & plan & 23.9 & 24.1 & 23.3 & 29.8 & 28.8 & 32.8 \\
        Chronos-3 473M$^{\ast}$ & past & 23.8 & 24.2 & 22.7 & 29.9 & 28.8 & 32.9 \\
        Toto 2.0 2.5B$^{\ast\dagger}$ & plan & 14.0 & 18.7 & 0.5 & 27.0 & 25.7 & 30.9 \\
        Toto 2.0 2.5B$^{\ast\dagger}$ & past & 14.1 & 19.2 & $-0.3$ & 27.1 & 25.7 & 30.8 \\
        Timestral 209M$^{\ast}$ & past & 17.6 & 18.4 & 15.2 & 25.2 & 23.1 & 31.0 \\
        TimesFM 2.5 231M & none & 19.6 & 20.9 & 15.9 & 23.8 & 23.9 & 23.4 \\
        TimesFM 2.5 231M & plan & 18.1 & 19.7 & 13.6 & 18.7 & 20.1 & 14.9 \\
        \midrule
        \multicolumn{8}{l}{\emph{Foundation models, fine-tuned on our data}} \\
        Toto 2.0 313M & past & \na & \na & \na & 26.8 & 26.0 & 29.3 \\
        Chronos-2 119M & none & \na & \na & \na & 26.1 & 25.9 & 26.8 \\
        Chronos-2 119M & plan & \na & \na & \na & 25.9 & 25.8 & 26.4 \\
        TimesFM 2.5 231M & none & \na & \na & \na & 25.3 & 25.2 & 25.5 \\
        TimesFM 2.5 231M & plan & \na & \na & \na & 20.3 & 21.5 & 16.8 \\
        \midrule
        Lead, plan & & $+12.8$ {\scriptsize$[11.3, 14.4]$} & $+12.9$ {\scriptsize$[11.3, 14.7]$} & $+12.5$ {\scriptsize$[9.3, 16.0]$} & $+6.8$ {\scriptsize$[5.2, 8.5]$} & $+8.1$ {\scriptsize$[6.4, 10.1]$} & $+3.0$ {\scriptsize$[0.0, 6.8]$} \\
        Lead, no plan & & $+10.9$ {\scriptsize$[9.6, 12.4]$} & $+11.3$ {\scriptsize$[9.9, 12.8]$} & $+9.9$ {\scriptsize$[7.1, 13.3]$} & $+4.8$ {\scriptsize$[3.4, 6.5]$} & $+6.6$ {\scriptsize$[5.2, 8.4]$} & $-0.3$ {\scriptsize$[-2.8, 3.2]$} \\
        \midrule
        \multicolumn{2}{l}{Hindsight level oracle} & 39.5 & 39.5 & 39.6 & 39.5 & 39.5 & 39.6 \\
        \bottomrule
      \end{tabular}
    \end{footnotesize}
  \end{center}
  \tabnotes{Calls column, from CloudTrail and the Kubernetes audit log: ``none'', no calls; ``past'', the calls already made in the context window; ``plan'', those and the calls planned for the forecast window. $^\ast$Reads every series of a session jointly. $^\dagger$Reads its history and covariates in 32-minute patches, longer than 13 minutes. The two \model{} rows are different configurations (\cref{tab:versions}), so their gap is not the plan's worth. \na: not run.}
\end{table*}

\Cref{tab:mixed} repeats the comparison on \textsc{Mixed}, where most of the scored error comes from the application metrics of Kubernetes pods.
Baselines read 13 minutes or 17 hours of history and the calls of CloudTrail and of the Kubernetes audit log as covariates; the strongest of them read every series of a session jointly.
At 13 minutes, where only the zero-shot baselines were run, \model{} leads the best of them by 12.8 points with the plan on both sides and by 10.9 without it.
At 17 hours, the best baseline, Chronos-3 473M, comes within 6.8 points overall and 8.1 on Kubernetes with the plan, and within 4.8 and 6.6 without it.
The plan does not help the baselines here: at 17 hours it costs TimesFM~2.5 five points, zero-shot or fine-tuned, and moves no other baseline by more than about a point.
The best fine-tuned baseline scores 26.8.
Absolute skill is lower than on \textsc{Aws} for \model{} and, at 17 hours, every baseline except TimesFM~2.5, and the oracle row says why: knowing each series' exact future level is worth only 39.5 here, because application metrics under steady load are close to white noise around a level.
\model{} with the plan scores 36.6, close to that oracle.

\subsection{Beyond the fleet average}
\label{sec:device}

\textbf{Resource by resource.}
The scores above are for the fleet's averages.
\modelx{}, the larger configuration (\cref{sec:model}), also forecasts each resource on its own: every server, load balancer, target group and database in its context, metric by metric (\cref{tab:types} gives the fleet's averages by type at $13{\rightarrow}12$).
Scored on each resource's own series against that resource's own copy-last, at $60{\rightarrow}12$ and given the plan, it removes 45.3\% of the error, and 66.4\% in the windows where servers are launched, stopped, rebooted or terminated during the forecast (\cref{tab:device}).
The skill holds on every type: from 36.1 on load balancers to 71.4 on databases over all windows, and from 55.4 to 87.3 where the fleet changes.

\begin{table}[t]
  \caption{\modelx{} resource by resource on the held-out \textsc{Aws} account, $60{\rightarrow}12$, given the plan: share of each resource's own copy-last error removed, over every metric and forecast minute of the resources in the context. All: all windows. Lifecycle: windows where a server is launched, started, stopped, rebooted or terminated during the forecast. Mean of three seeds.}
  \label{tab:device}
  \begin{center}
    \begin{small}
      \setlength{\tabcolsep}{4pt}
      \begin{tabular}{lrrr}
        \toprule
        Resource type & Values & All & Lifecycle \\
        \midrule
        EC2 instances & 1.04M & 40.7 & 60.2 \\
        Load balancers & 0.20M & 36.1 & 55.4 \\
        Target groups & 0.29M & 47.1 & 87.3 \\
        RDS databases & 0.25M & 71.4 & 74.4 \\
        \midrule
        All & 1.78M & 45.3 & 66.4 \\
        \bottomrule
      \end{tabular}
    \end{small}
  \end{center}
  \tabnotes{Values: scored values over all windows; the lifecycle windows hold 73 thousand of them. A resource that first reports during the forecast has no copy-last and is not scored here (0.8\% of values).}
\end{table}

\textbf{Generating telemetry.}\label{sec:generative}
Because \modelg{} generates futures rather than a single forecast, it can also produce telemetry to train and test other models.
Two tests check that its samples are realistic.
The first is their spread: when the same action is run twice on twin environments, the two recorded runs differ by some amount, and two samples of \modelg{} for the same input differ by 0.92 of that amount, close to the variability of the real cloud.
The second is their use as training data: a copy of \model{} trained only on futures generated by \modelg{}, each with its recorded context and plan, and tested on recorded telemetry, keeps 90\% of the skill of the same model trained on the recorded futures (35.5 against 39.6).
With a fine-tuned tabular foundation model as the generator \citep{hollmann2025tabpfn}, it keeps 55\%.
This test uses a short training schedule and measures skill against the strongest of five simple reference forecasts, so its numbers are not those of \cref{tab:main}.
We will report next on the realism of generated telemetry series by series, on the resources its samples create and remove, and on environments generated from end to end.

\section{Conclusion}
\label{sec:conclusion}

Cloud infrastructure is a world with its own physics, and its actions are written down: every change is an API call.
That makes it a natural place to learn a world model.
We introduced Digital World Models and built two of them.
\model{} 1.3M, a latent predictive model, and \modelg{} 8.0M, a diffusion model, both lead 29 forecasting models, run in more than 50 configurations, on a held-out account, foundation models of up to 2.5B parameters among them.
With identical inputs, \model{} scores nearly twice the best foundation model; given 17 hours of history, the foundation models still trail both \dwm{}s, and trail most where a planned call changes the environment.
Without the plan, \model{} leads on each of eight accounts held out in turn; with it, it leads on 530 unseen sessions of a larger benchmark that adds Kubernetes workloads, recorded in 25 AWS accounts.
Foundation models fine-tuned on the same data stay far behind: the lead comes from models built to read an environment, not from the data alone.

Our data comes from scenario workloads on real infrastructure, from one cloud provider and one orchestrator, and a held-out account is a new environment from the same workload generator.
Its successor is being recorded now, on several times as many environments and on two cloud providers, with incidents as well as planned changes; \model{} will grow with it (\cref{app:size}), and its evaluation is moving to infrastructure we did not build.

As agents take over more of the operation of infrastructure, at a speed no human review can follow, a check before each action matters more.
We see Digital World Models as that check: a layer between agents and the infrastructure they act on, where an action is tried before it is taken.
Our goal is autonomous infrastructure: a cloud that foresees the effect of each change before it is made, and keeps itself healthy.

\section*{Software and Data}

The model, its weights and the data it is trained and evaluated on are proprietary and are not released with this note, which describes the model only at the level needed to read the experiments.
Baseline models were run from their public checkpoints under the settings given in \cref{app:details}, and comparisons are made on identical rows with paired intervals unless marked, so that the protocol can be repeated on other data.

\section*{AI Use Statement}

AI coding assistants based on large language models were used throughout this work, under the authors' direction: to implement some of the code and review it, to launch and monitor experiments, to analyze results, and to draft and edit parts of this manuscript.
The authors designed the research, verified the results reported here against recorded experiment runs, and take full responsibility for the content of the paper.

\section*{Impact Statement}

This work aims at safer operation of digital infrastructure: a model that predicts the consequences of a change before it is applied could help prevent the outages and security incidents that changes cause, whether an engineer or an AI agent makes them, and reduce the over-provisioning that guards against them.
Two risks deserve attention.
A learned simulator can be wrong with confidence, and acting on its forecasts without safeguards could cause the incidents it is meant to prevent; we therefore state that choosing between actions from the model's forecasts is not yet solved.
And a model of how infrastructure responds to actions could inform an attacker as well as an operator; access to such models, and to the telemetry they are trained on, should be controlled accordingly.

\bibliography{references}
\bibliographystyle{icml2027}

\newpage
\appendix
\onecolumn

\section{Full Results on the \textsc{Aws} Benchmark}
\label{app:full}

\Cref{tab:full} lists the strongest model of each family and size in the $13{\rightarrow}12$ comparison.
Foundation-model rows are on \model{}'s exact rows, except the fine-tuned ones, which are on 99\% of them.

\textbf{By resource type.}
\Cref{tab:types} splits the comparison by resource type.
Each of our three models leads the best foundation model on every type: by 4.3 to 17.9 points for \model{}, 8.2 to 23.7 for \modelx{} and 2.7 to 16.3 for \modelg{}.
Every 95\% interval, from the paired day-block bootstrap of \cref{app:details}, lies above zero; the lowest bounds are 3.0 for \model{} (EC2 instances), 7.1 for \modelx{} and 1.7 for \modelg{} (both on load balancers).

\begin{table}[H]
  \caption{\textsc{Aws}, $13{\rightarrow}12$, by resource type, every model given the plan, on identical rows. Best baseline: the best of the 18 zero-shot foundation models on that type (Chronos-3 473M, except Chronos-3 1.5B on load balancers).}
  \label{tab:types}
  \begin{center}
    \begin{small}
      \begin{tabular}{lrrrr}
        \toprule
        Resource type & \model{} & \modelx{} & \modelg{} & Best baseline \\
        \midrule
        EC2 instances & 47.6 & \textbf{53.1} & 51.9 & 41.6 \\
        Load balancers & 36.4 & \textbf{40.4} & 34.9 & 32.2 \\
        Target groups & 52.9 & \textbf{57.3} & 53.2 & 36.9 \\
        RDS databases & 70.6 & \textbf{76.4} & 64.0 & 52.7 \\
        \midrule
        All & 52.5 & \textbf{57.4} & 50.8 & 41.2 \\
        \bottomrule
      \end{tabular}
    \end{small}
  \end{center}
\end{table}

\textbf{Deep models and the plan.}
At default settings and 13 minutes of history, on \model{}'s rows, TFT scores 5.1 without the plan and 3.4 with it, N-HiTS $-4.5$ and $-2.8$, TiDE $-14.9$ and $-12.9$: the plan adds at most 2.0 points to a deep model and makes TFT worse.
Tuned deep models were not run with the plan.

\textbf{Fine-tuned models without covariates.}
With 17 hours of history and no covariates, the fully fine-tuned models score 33.9 (Toto~2.0 313M), 30.8 (Chronos-2) and 28.8 (TimesFM~2.5) on the full battery rows.
On those rows the zero-shot models score 33.4, 23.1 and 22.3, so fine-tuning adds 0.5, 7.7 and 6.5 points.

\textbf{Ablations.}\label{sec:ablations}
\Cref{tab:ablations} varies pretraining and the number of training accounts.
Starting from a randomly initialized encoder costs 2.5 to 3.3 points, on every seed and on both builds of the \textsc{Aws} data (12 of 12 runs).
Skill rises with the number of training environments, by about 2 points per doubling, and has not saturated at six; making the model wider or deeper moves it by less than a point.

\begin{table}[H]
  \caption{Ablations of the base model on \textsc{Aws}, $13{\rightarrow}12$: change in skill against the same configuration (51.9 with the plan and 47.1 without, mean of three seeds), which is the base configuration of \cref{tab:main} on a shorter training schedule, in runs separate from those of \cref{tab:loao}. Its plan variant reads the calls with their outcome fields, which affects every row alike.}
  \label{tab:ablations}
  \begin{center}
    \begin{small}
      \begin{tabular}{lrr}
        \toprule
        Change & Plan & No plan \\
        \midrule
        No pretraining & $-2.5$ & $-3.3$ \\
        \midrule
        1 training account$^\dagger$ & $-6.8$ & $-6.5$ \\
        2 training accounts$^\dagger$ & $-3.2$ & $-3.3$ \\
        4 training accounts$^\dagger$ & $-1.0$ & $-1.4$ \\
        \bottomrule
      \end{tabular}
    \end{small}
  \end{center}
  \tabnotes{$^\dagger$One seed, against the same seed of the reference; otherwise three seeds.}
\end{table}

\begin{table}[p]
  \caption{\textsc{Aws}, $13{\rightarrow}12$, held-out account: skill with 13 minutes of history and, where run, with 17 hours. \model{} reads 13 minutes and a coarse 8-hour summary. Marks and sizes as in \cref{tab:main}; the default deep models given no calls are smaller (TFT 0.9M, N-HiTS 2.4M, TiDE 0.9M). Chronos-3 was scored after the battery, with 17 hours only. Fine-tuned and deep models are trained on our six training accounts; tuned deep models use 20 trials each. Level oracle: the hindsight oracle of \cref{tab:main}, knowing the median of the 12 target minutes or of each 6-minute half.}
  \label{tab:full}
  \begin{center}
    \begin{small}
      \setlength{\tabcolsep}{4pt}
      \begin{tabular}{lrlrr}
        \toprule
        Model & Size & Calls & 13 min & 17 h \\
        \midrule
        \modelx{}$^\S$ & 7.8M & plan & \multicolumn{2}{c}{57.4} \\
        \modelx{}$^\S$ & 7.6M & none & \multicolumn{2}{c}{54.4} \\
        \model{} & 1.3M & plan & \multicolumn{2}{c}{52.5} \\
        \model{} & 1.3M & none & \multicolumn{2}{c}{48.3} \\
        \modelg{} & 8.0M & plan & 50.8 & \na \\
        \modelg{} & 8.0M & none & 45.1 & \na \\
        \midrule
        \multicolumn{5}{l}{\emph{Foundation models, zero-shot, given the plan}} \\
        Chronos-3$^\ast$ & 473M & plan & \na & 41.2 \\
        Chronos-3$^\ast$ & 1.5B & plan & \na & 40.5 \\
        Chronos-3$^\ast$ & 156M & plan & \na & 40.2 \\
        Timestral$^\ast$ & 209M & plan & 8.4 & 39.8 \\
        Timestral$^\ast$ & 123M & plan & 7.8 & 37.4 \\
        Chronos-3$^\ast$ & 46M & plan & \na & 36.0 \\
        Timestral$^\ast$ & 28M & plan & 6.4 & 34.6 \\
        Chronos-3$^\ast$ & 25M & plan & \na & 34.5 \\
        Toto 2.0$^{\ast\dagger}$ & 2.5B & plan & 3.2 & 33.1 \\
        Toto 2.0$^{\ast\dagger}$ & 313M & plan & 1.3 & 31.6 \\
        Timestral$^\ast$ & 5.2M & plan & 5.7 & 29.4 \\
        Toto 2.0$^{\ast\dagger}$ & 22M & plan & $-0.7$ & 28.6 \\
        Chronos-2$^\ast$ & 119M & plan & 6.6 & 27.9 \\
        $t_0$-gamma$^\ast$ & 256M & plan & 2.6 & 24.8 \\
        $t_0$-beta$^\ast$ & 256M & plan & 3.2 & 21.6 \\
        $t_0$-alpha$^\ast$ & 102M & plan & 1.5 & 16.7 \\
        TimesFM 2.5 & 231M & plan & $-3.7$ & 13.7 \\
        Moirai 1.1$^\ast$ & 91M & plan & $-0.9$ & 4.5 \\
        \midrule
        \multicolumn{5}{l}{\emph{Foundation models, zero-shot, without the plan}} \\
        Chronos-3$^\ast$ & 473M & none & \na & 38.4 \\
        Chronos-3$^\ast$ & 1.5B & none & \na & 38.2 \\
        Chronos-3$^\ast$ & 156M & none & \na & 37.5 \\
        Timestral$^\ast$ & 209M & past calls & 8.2 & 36.2 \\
        Timestral$^\ast$ & 209M & none & 5.7 & 35.5 \\
        Chronos-3$^\ast$ & 46M & none & \na & 33.8 \\
        Toto 2.0 & 2.5B & none & 0.9 & 33.5 \\
        Chronos-3$^\ast$ & 25M & none & \na & 31.8 \\
        Timestral & 209M & none & 11.3 & 31.4 \\
        TiRex & 35M & none & 13.4 & 25.0 \\
        TimesFM 2.5 & 231M & none & 13.6 & 22.4 \\
        \midrule
        \multicolumn{5}{l}{\emph{Foundation models, fine-tuned on our data (17 h only)}} \\
        Chronos-2 & 119M & plan & \na & 37.7 \\
        Toto 2.0 & 313M & past calls & \na & 32.0 \\
        TimesFM 2.5 & 231M & plan & \na & 17.6 \\
        \midrule
        \multicolumn{5}{l}{\emph{Deep models trained on our data, default (13 min only)}} \\
        TFT & 3.9M & plan & 3.4 & \na \\
        N-HiTS & 2.9M & plan & $-2.8$ & \na \\
        TiDE & 1.1M & plan & $-12.9$ & \na \\
        \midrule
        \multicolumn{5}{l}{\emph{Deep models trained on our data, tuned (13 min only)}$^\ddagger$} \\
        N-BEATS & & none & 26.8 & \na \\
        N-HiTS & & none & 26.4 & \na \\
        TFT & & none & 21.8 & \na \\
        PatchTST & & none & 16.7 & \na \\
        \midrule
        \multicolumn{3}{l}{Level oracle, 12-min median} & \multicolumn{2}{c}{46.2} \\
        \multicolumn{3}{l}{Level oracle, 6-min medians} & \multicolumn{2}{c}{56.4} \\
        \bottomrule
      \end{tabular}
    \end{small}
  \end{center}
\end{table}

\clearpage
\section{Every Account Held Out}
\label{sec:loao}

\begin{table}[H]
  \caption{Leave one account out, $13{\rightarrow}12$: each of the eight \textsc{Aws} accounts is the test account in turn, with the other seven for training and validation, every model scored on identical rows of that account. \model{} is the base configuration of \cref{tab:main} (1.3M trained parameters) trained for half the steps, mean of three seeds. Best baseline: the best zero-shot single-series foundation model of each account's battery, with history only (TimesFM~2.5 with 13 minutes, Toto~2.0 2.5B with 17 hours). Lead: \model{} without the calls over the 17-hour baseline.}
  \label{tab:loao}
  \begin{center}
    \begin{small}
      \setlength{\tabcolsep}{4.5pt}
      \begin{tabular}{lrrrrr}
        \toprule
        & \multicolumn{2}{c}{\model{}} & \multicolumn{2}{c}{Best baseline} & \\
        Account & plan & none & 13 min & 17 h & Lead \\
        \midrule
        A & 51.7 & 47.0 & 13.6 & 33.5 & $+13.5$ \\
        B & 51.1 & 46.6 & 14.3 & 34.1 & $+12.5$ \\
        C & 51.8 & 48.9 & 15.0 & 34.2 & $+14.7$ \\
        D & 50.9 & 46.7 & 14.3 & 33.7 & $+13.0$ \\
        E & 51.7 & 47.2 & 15.3 & 34.6 & $+12.6$ \\
        F & 51.5 & 48.0 & 14.6 & 35.2 & $+12.8$ \\
        G & 51.3 & 47.6 & 13.3 & 33.7 & $+13.9$ \\
        H & 52.5 & 48.2 & 14.0 & 33.6 & $+14.6$ \\
        \midrule
        Mean & \textbf{51.5} & \textbf{47.5} & 14.3 & 34.1 & $+13.5$ \\
        \bottomrule
      \end{tabular}
    \end{small}
  \end{center}
  \vskip -0.1in
\end{table}

A single test account could be an easy one.
\Cref{tab:loao} trains and tests eight times, each time holding out a different account.
\model{} scores between 50.9 and 52.5 with the plan and between 46.6 and 48.9 without it, a spread of 1.6 and 2.3 points across accounts.
Without the plan on either side, it leads the best single-series zero-shot foundation model given 17 hours of history on every account, by 12.5 to 14.7 points and $+13.5$ $[12.7, 14.2]$ on average.
Given the plan, its average lead over the same history-only baseline is $+17.5$ $[16.8, 18.1]$; $+4.0$ $[3.5, 4.5]$ of it is the plan, which no baseline was given per account.
These intervals resample the eight accounts, so they describe a new account from the same generator; resampling days within each account instead gives $[12.8, 14.0]$ for the history-only lead.
Configurations were chosen on account A alone, yet account A ranks fourth of eight on the lead: the choice did not favour it.
The seven other accounts guard against selection on one account; they do not test new applications (\cref{sec:data}).
The 13-minute column shows TimesFM~2.5 on every account; on one account TiRex scores 0.04 higher.

\section{Across Builds of the Data}
\label{sec:versions}

\begin{table*}[!ht]
  \caption{Lead of \model{} over the best baseline on each build of the data, in points of skill (\cref{eq:skill}), with 95\% intervals from a paired bootstrap over days (session-days on \textsc{Mixed}); $13{\rightarrow}12$ unless marked. Each build has its own test set and its own trained models, so leads compare across builds and scores do not. Base: the configuration of \cref{sec:model}; latest: the most recent configuration trained on that build (\modelx{} on \textsc{Aws}, the plan row of \cref{tab:mixed} on \textsc{Mixed}). The baseline is the best one given the calls and 17 hours, in both blocks, except where marked.}
  \label{tab:versions}
  \begin{center}
    \begin{small}
      \setlength{\tabcolsep}{3pt}
      \begin{tabular}{lrrcccc}
        \toprule
        & Size, & Test windows & \multicolumn{2}{c}{All windows} & \multicolumn{2}{c}{Action windows} \\
        \cmidrule(lr){4-5}\cmidrule(lr){6-7}
        Build & base / latest & (action) & Base & Latest & Base & Latest \\
        \midrule
        \multicolumn{7}{l}{\emph{\model{} given the calls}} \\
        \textsc{Aws} & 1.3M / 7.8M & 3,219 (250) & $+11.3$ $[9.7, 13.0]$ & $+16.2$ $[14.6, 17.9]$ & $+30.8$ $[26.7, 35.6]$ & $+34.6$ $[30.6, 39.3]$ \\
        \textsc{Aws}, $60{\rightarrow}12$ & 1.2M / 7.8M & 1,117 (82) & $+10.3$ $[8.0, 12.4]$ & $+18.1$ $[16.1, 20.1]$ & \na & $+38.1$ $[31.1, 46.0]$ \\
        \textsc{Mixed}, earlier$^a$ & 11.8M / 12.5M & 1,948 (210) & \na & $+14.8$ $[13.1, 17.0]$ & \na & $+29.9$ $[24.5, 34.6]$ \\
        \textsc{Mixed} & 12.6M / 12.6M & 2,308 (239) & $+5.4$ $[3.7, 7.1]$ & $+6.8$ $[5.2, 8.5]$ & $+20.4$ $[14.6, 26.0]$ & $+22.5$ $[16.2, 28.1]$ \\
        \midrule
        \multicolumn{7}{l}{\emph{\model{} without the calls}} \\
        \textsc{Aws}, earlier$^b$ & 1.3M / \na & 1,903 & $+9.7$ $[7.4, 12.1]$ & \na & \na & \na \\
        \textsc{Aws} & 1.3M / 7.6M & 3,219 (250) & $+7.1$ $[5.4, 8.9]$ & $+13.3$ $[11.4, 15.2]$ & $+13.4$ $[8.2, 19.1]$ & $+25.7$ $[20.9, 31.2]$ \\
        \textsc{Aws}, $60{\rightarrow}12$ & 1.2M / 7.6M & 1,117 (82) & $+5.7$ $[3.7, 7.6]$ & $+14.5$ $[12.1, 16.5]$ & $+12.8$ $[6.8, 19.7]$ & $+29.4$ $[22.5, 36.4]$ \\
        \textsc{Mixed}, earlier$^a$ & 11.7M / 12.3M & 1,948 (210) & $+13.1$ $[11.5, 15.2]$ & $+13.7$ $[12.1, 15.7]^c$ & $+24.0$ $[19.5, 28.5]$ & $+25.0$ $[20.3, 29.3]^c$ \\
        \textsc{Mixed} & 12.4M / \na & 2,308 (239) & $+4.9$ $[3.4, 6.5]$ & \na & $+17.1$ $[11.8, 22.4]$ & \na \\
        \bottomrule
      \end{tabular}
    \end{small}
  \end{center}
  \tabnotes{Action windows: windows whose 12 forecast minutes hold a state-changing call, the 17 kinds of \cref{tab:actions} on AWS and any write to a deployment, service, configuration map, namespace or network policy on Kubernetes. Baselines: on \textsc{Aws} at $13{\rightarrow}12$, Chronos-3 473M on all windows (41.2) and Timestral 209M on action windows (45.4); at $60{\rightarrow}12$, Timestral 209M (39.1 and 40.1; Chronos-3 was not run there with 17 hours); on \textsc{Mixed}, Chronos-3 473M (29.8 and 20.8). $^a$No baseline was given calls on this build; the best are TimesFM~2.5 on all windows (22.1) and TiRex on action windows (16.2). $^b$Tested on the held-out account over earlier weeks, against Toto~2.0 2.5B with 17 hours and no calls (35.5). $^c$Two seeds; otherwise the mean of three. Size: trained parameters of the base and latest models. \na: not trained, or not scored with the calls as requested.}
\end{table*}

A lead measured on one build of the data could belong to that build.
Our data grew in four builds (\cref{tab:versions}): an earlier \textsc{Aws} build with 10.5M training rows (a row is one resource's report or one event in one minute), tested on the same held-out account over earlier weeks; \textsc{Aws}, with 18.9M; an earlier \textsc{Mixed} build, which adds Kubernetes and AWS sessions to the \textsc{Aws} corpus, with 35.2M; and \textsc{Mixed}, with 37.4M.
On each build we trained the base configuration, and on the three later builds also the latest configuration we had; each model is scored against its build's baseline battery on identical rows.

\textbf{Every build.}
The lead holds on every build, with the calls and without them: 4.9 to 18.1 points on all windows, with every interval above zero.
The lower block sets \model{} without the calls against a baseline given them. Against the best baseline also denied them, the base model's lead on \textsc{Aws} is $+9.9$ $[8.3, 11.4]$ on all windows (Chronos-3 473M) and $+24.6$ $[20.2, 29.3]$ on the action windows (Chronos-3 156M).
The lead is larger on the action windows in every cell: 12.8 to 38.1 points, two to four times the all-window lead when \model{} is given the calls, because \model{} gains there while the baselines gain little or lose.
On \textsc{Mixed}, Chronos-3 473M given the calls falls from 29.8 on all windows to 20.8 on its 239 action windows, while the latest \model{} rises from 36.6 to 43.3; on \textsc{Aws}, Timestral rises from 39.8 to 45.4 and the base \model{} from 52.5 to 76.2.

\textbf{The generative model.}
\modelg{} has been scored on the earlier \textsc{Mixed} build as well as on \textsc{Aws}.
It leads that build's best baseline by $+8.9$ $[6.9, 11.3]$ points on all windows and by $+21.1$ $[16.5, 25.4]$ on the action windows, so the lead of a \dwm{} over the forecasters on Kubernetes does not rest on one architecture either.
Its results on the current build, and with every account held out in turn, will follow.

\textbf{Action windows on Kubernetes.}
Action windows weigh less on Kubernetes. On \textsc{Aws} an action window holds about three times the copy-last error of an average one: 7.8\% of the windows carry 25\% of the error.
On \textsc{Mixed} the ratio is 1.5, because most Kubernetes actions change deployments, whose effect on the pooled metrics of pods is small next to their noise; with the calls, action-window scores are 41 to 46 on the two \textsc{Mixed} builds, against 76 to 80 on \textsc{Aws}.

\textbf{Base and latest configurations.}
On \textsc{Aws} the latest configuration adds 5 to 9 points to the base one on all windows; on the action windows it adds 12 to 17 without the calls and 4 with them, where the base model already scores 76.2.
On the two \textsc{Mixed} builds it adds about a point on all windows and one to two on the action windows, where noise around a level sets most of the score (\cref{sec:mixed}).

\section{Evaluation Details}
\label{app:details}

\textbf{Baselines.}
Foundation models are run from their public checkpoints, at a context of 13, 36 or 60 minutes to match \model{}, and at 1,024 minutes.
Models that accept covariates receive the per-minute counts of past calls and platform events as past covariates and those of the planned calls as known-future covariates.
Fine-tuned models are trained on the six training accounts with 1,024 minutes of context.
Deep models are trained on the series of the six training accounts; tuned variants use 20 trials of a tree-structured Parzen estimator \citep{bergstra2011tpe}, each of at most 5,000 steps, selected on the validation account.
Every foundation-model row of \cref{tab:mixed} reads its 13 or 1,024 minutes as minutes, with a gap where a series did not report.
An earlier pass without covariates read each series' last 1,024 observations, trimmed to the shortest context in a batch, and on \textsc{Mixed}, where many sessions last under an hour, it scored the same models 2 to 6 points lower (fine-tuned Chronos-2 22.4 against 26.1, zero-shot TimesFM~2.5 21.6 against 23.8); we report the stronger pass.
On \textsc{Aws}, where series report throughout, the two passes agree within about a point.

\textbf{Action windows.}
On \textsc{Aws}, an action window is one whose 12 forecast minutes hold a call of one of 17 kinds: launching, stopping or terminating servers; creating, rebooting or deleting a database; deleting a volume; creating or deleting a network or a load balancer; creating or deleting a bucket (one kind); removing servers from a load balancer; opening a firewall port; creating a role; allocating or releasing an address.

\textbf{Kinds of change.}
\Cref{tab:phases} assigns each action window to the first kind it fits.
Teardown: the horizon removes servers from a load balancer, or stops servers and launches none.
Build: it creates a network, a database or a load balancer.
Bring-up: its only state-changing call launches one server, with or without an address.
Database reboot: its only state-changing call is a reboot.
The seven windows left over hold two launches of eight and ten servers and five removals of leftover resources.

\textbf{Intervals.}
For differences between two models on the same rows we resample days of the test account in blocks of 1,440 minutes, 2,000 times, and report the 2.5 and 97.5 percentiles of the paired difference.
The action windows of \cref{tab:actions} are resampled by day as well; resampling windows instead gives intervals within half a point of these.
On \textsc{Mixed} a block is one session's windows within a UTC day (539 blocks); \model{}'s skill in each draw is the mean of its three seeds'.

\textbf{The models compared.}
\Cref{tab:arch} lists the models compared, by what they are and what they read.

\begin{table*}[!ht]
  \caption{The models compared, by what they are and what they read, from their papers and model cards. Sizes are those we ran. At one sample a minute, a 32-step patch covers 32 minutes: more than the 12-minute horizon.}
  \label{tab:arch}
  \begin{center}
    \begin{footnotesize}
      \setlength{\tabcolsep}{4pt}
      \begin{tabular}{@{}l >{\raggedright\arraybackslash}p{2.6cm} >{\raggedright\arraybackslash}p{2.5cm} >{\raggedright\arraybackslash}p{2.8cm} >{\raggedright\arraybackslash}p{2.9cm} >{\raggedright\arraybackslash}p{3.1cm}@{}}
        \toprule
        Model & Backbone & Input unit & Across series & Calls of the horizon & Trained on \\
        \midrule
        Chronos-3 & encoder, 25M--1.5B & patch of a series & group attention & numeric covariates, or text statements & real and synthetic series; synthetic events described in text \\
        Chronos-2 & encoder, 119M & patch of a series & group attention & numeric covariates & real univariate series; synthetic multivariate \\
        Timestral & causal encoder, 5M--209M & 32-step patch & variate attention, every fourth block & numeric covariates, as tokens of their own & synthetic series, then real and synthetic \\
        Toto 2.0 & decoder, 22M--2.5B & 32-step patch & variate attention & numeric variates (released code) & observability metrics (42.5\%) and synthetic series \\
        $t_0$ & causal transformer, 102M--256M & 32-step patch & variate attention, one layer in three & numeric covariates, as variates & public and synthetic series \\
        Moirai 1.1 & masked encoder, 91M & patch of 32 to 128 steps & all variates in one sequence & numeric covariates, as variates & 27B observations, cloud traces among them \\
        TimesFM 2.5 & decoder, 231M & patch of a series & none & a linear regression outside the network & search trends, page views, synthetic series \\
        TiRex & xLSTM, 35M & 32-step patch & none & none & public and synthetic series \\
        \midrule
        \model{} & transformer, 1.2M--12.6M & a resource, an event or a call & attention over the environment's tokens & the calls: name, arguments, targets & recorded environments with their control plane \\
        \bottomrule
      \end{tabular}
    \end{footnotesize}
  \end{center}
\end{table*}

\textbf{Size as the data grows.}\label{app:size}
\model{} is small because its data is.
On this data capacity does not bind (\cref{sec:ablations}).
With more, and more varied, environments we expect a larger model to pay, and we have not measured by how much.
As an order of magnitude, suppose the best size grows in proportion to the data, as reported for language models \citep{hoffmann2022chinchilla}.
A hundred times our data would then call for about 130M parameters, still below the 209M to 2.5B of the strongest baselines here, and parity with them would come at 160 to 1,900 times our data.
This is arithmetic, not a result.
At equal skill, a \dwm{} may stay smaller and cheaper than a general forecaster: it learns one domain rather than every domain, and it reads minutes of an environment where a forecaster reads hours of every series.

\end{document}